\documentclass[journal]{IEEEtran}
\IEEEoverridecommandlockouts
\usepackage{cite}
\usepackage{url}
\DeclareUrlCommand\ttUrl{\urlstyle{tt}}
\usepackage{amsmath,amssymb,amsfonts,amsthm}
\usepackage{bm}
\usepackage{graphicx}
\usepackage[caption=false,font=footnotesize]{subfig}
\usepackage{booktabs}
\usepackage{multirow}
\usepackage{xcolor}

\newtheorem{proposition}{Proposition}
\newtheorem{remark}{Remark}
\newcommand{\R}{\mathbb{R}}
\newcommand{\E}{\mathbb{E}}

\begin{document}
\bstctlcite{IEEEexample:BSTcontrol}

\title{Physics-Aware Generative Trajectory Planning\\ at the Limits of Vehicle Handling}

\author{Seokjun Lee and Seung-Hyun Kong*,~\IEEEmembership{Senior Member,~IEEE}
\thanks{*Corresponding author (email: skong@kaist.ac.kr)}%
\thanks{Seokjun Lee and Seung-Hyun Kong are with the CCS Graduate School of Mobility, Korea Advanced Institute of Science and Technology, Daejeon, Korea, 34051 (email: \{seokjunlee, skong\}@kaist.ac.kr)}}

\maketitle

\begin{abstract}
Generative motion planners reproduce demonstrated trajectories, but geometric accuracy does not ensure admissible tire forces, and certified plans are not necessarily executed reliably, which becomes critical at the limits of vehicle handling. This paper presents a physics-aware flow-matching planner for this regime. The planner generates whitened, initial-state-constrained principal coefficients, a representation in which generation errors remain small in accelerations and tire-force demand and the measured pose and velocity are preserved by construction. A differentiable, vehicle-specific feasibility model with inverse dynamics, per-wheel load transfer, load-sensitive friction ellipses, tire-contact road barriers, and power and steering limits certifies every plan and defines terminal projection, a sequence of quadratic programs that corrects the generated coefficients after flow integration. The same model guides training through a friction penalty and reinforcement fine-tuning, which move the generator toward admissible samples. The planner is compared with 10 diffusion- and flow-based constraint-enforcement methods on a common backbone and verified in closed-loop racing and drifting. In closed-loop racing, it incurred 0.3 and 0 resets per 100\,km on the training racetracks and an unseen racetrack at a median latency of 81\,ms, against at least 3.5 and 39.1 for the compared methods. Planners with similar open-loop certification differed widely in closed-loop resets, showing that certified planners must be verified in closed loop.
\end{abstract}


\section{Introduction}
Generative models are increasingly adopted as action and trajectory decoders in vision-language-action (VLA) systems~\cite{kim2024openvla,black2024pi0,black2025pi05,nvidia2025gr00t} and end-to-end driving planners~\cite{liao2025diffusiondrive,xing2025goalflow,zheng2025diffusionplanner,zhou2025autovla,wang2025alpamayo}. Among generative approaches, flow matching~\cite{lipman2023flow,liu2023rectified} provides a continuous formulation with regression-based training and efficient sampling. However, reproducing demonstrated trajectories does not ensure that their derivatives and required forces are physically admissible. Executing physically untrackable trajectories can lead to loss of vehicle control and severe accidents. Physical feasibility has been identified as a challenge in AutoVLA~\cite{zhou2025autovla}, and the discrepancy between trajectory generation and physical execution has recently drawn attention in autonomous driving~\cite{zhong2026corridor,zhang2026dipc}. Its consequences, however, remain largely hidden in the low-speed everyday scenarios, such as urban driving, in which these models have mainly been evaluated. This problem becomes critical on slippery roads or during driving at the limits of vehicle handling, where the available tire forces are severely constrained. Rather than replacing conventional trajectory optimization, this work addresses a fundamental problem arising from the adoption of generative planners, namely how to make their outputs physically admissible and reliably executable by vehicles subject to dynamic constraints.

\begin{figure}[t]
\centering
{\footnotesize\textcolor[RGB]{225,30,30}{\rule[0.45ex]{2em}{1.5pt}}~Planned trajectory\quad\textcolor[RGB]{245,145,30}{\rule[0.45ex]{2em}{1.5pt}}~Actual trajectory}\\[-8pt]
\subfloat[Physically untrackable trajectory]{\includegraphics[width=0.537\columnwidth]{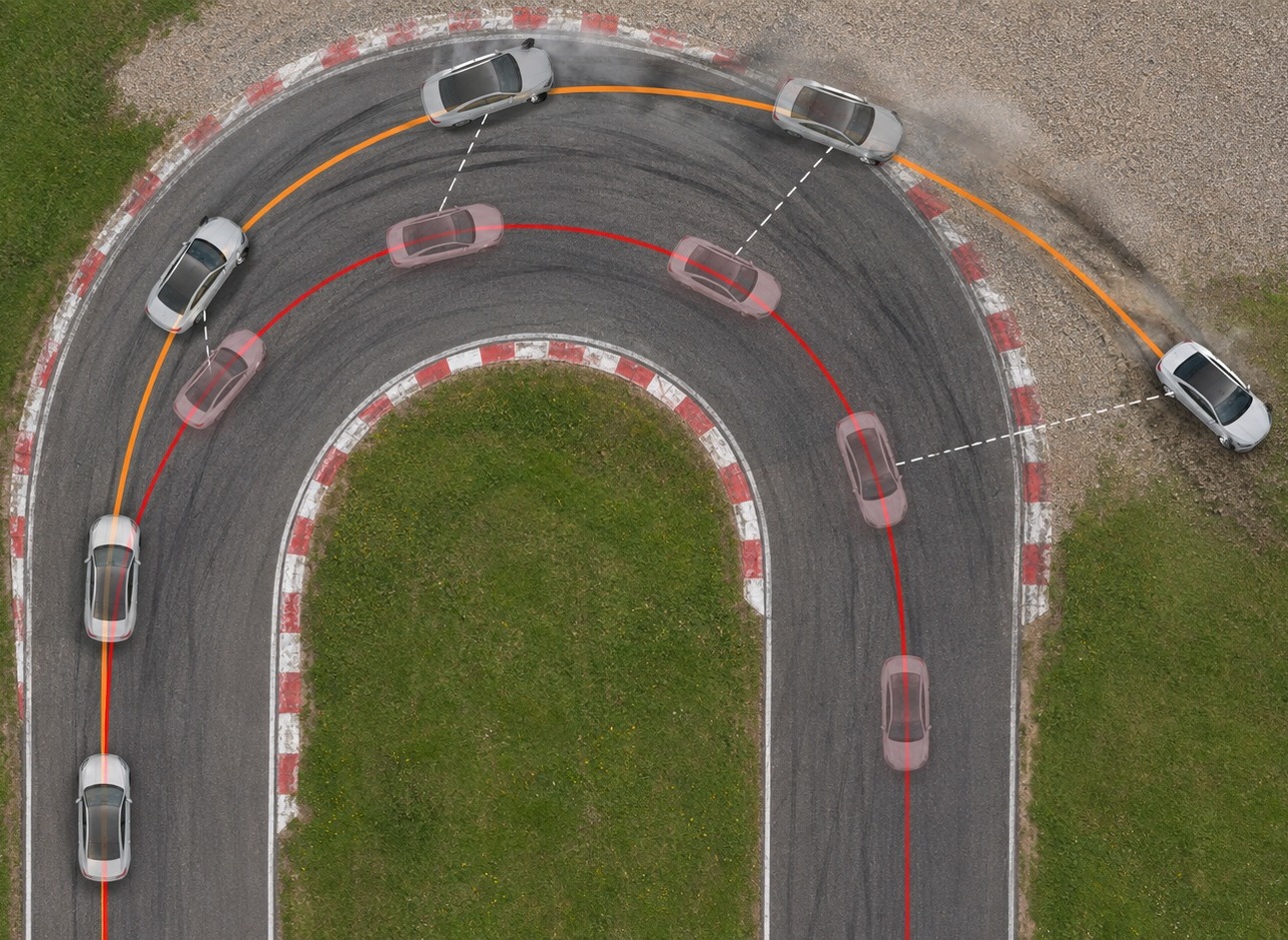}\label{fig:intro_a}}\hfill
\subfloat[Constraint-violating trajectory]{\includegraphics[width=0.443\columnwidth]{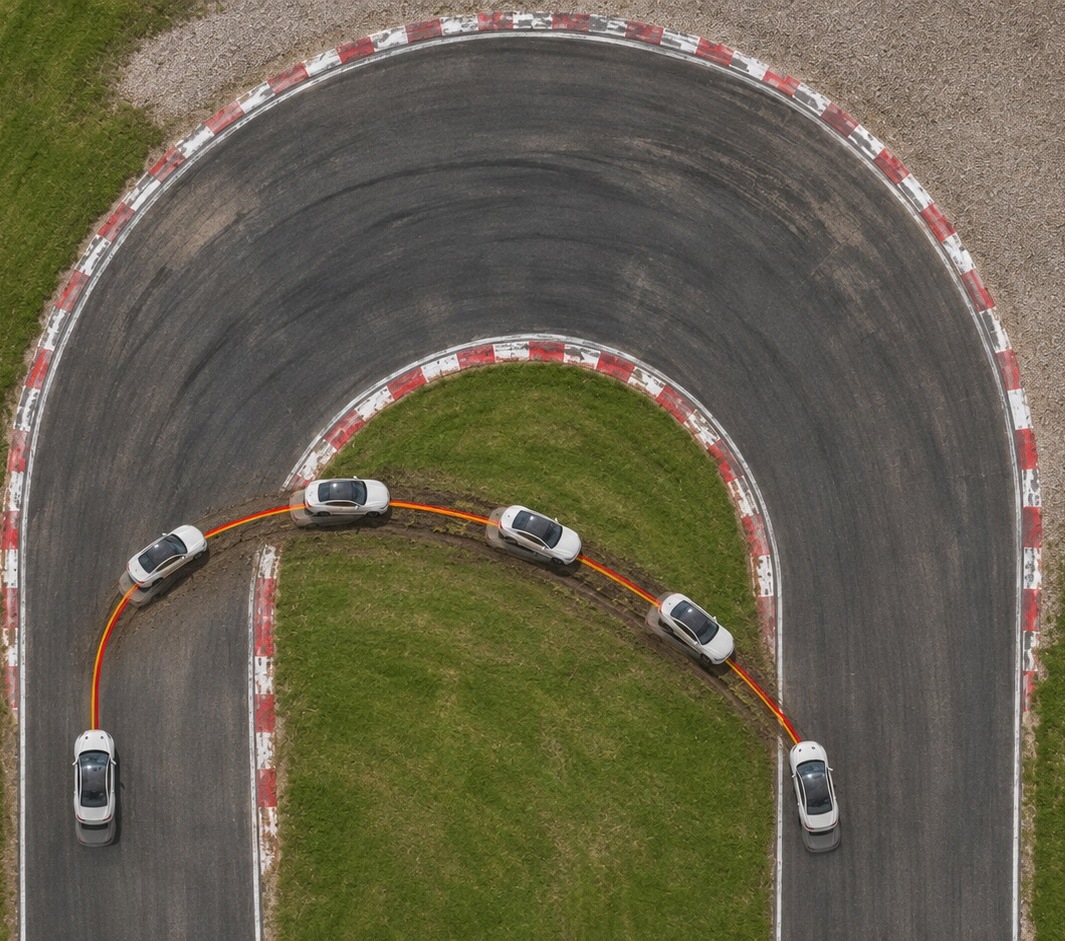}\label{fig:intro_b}}
\caption{Infeasible plans at a corner. Transparent and opaque vehicles mark planned and actual positions at equal time intervals. (a)~The plan exceeds the available tire forces, causing understeer and track departure. (b)~The plan violates the road boundary, causing track departure despite accurate tracking.}
\label{fig:intro}
\end{figure}

Deploying generative motion planners on physical vehicles exposes two distinct gaps that conventional trajectory prediction metrics fail to capture. First, geometric prediction accuracy does not imply physical feasibility. A plan close to the demonstrations can still exceed the limits of the vehicle, such as the available tire forces, the engine power, and the steering range, or leave the drivable area bounded by the road. For example, a geometrically plausible plan can demand more tire force than available, and an accurately tracked plan can still violate the road boundaries (Fig.~\ref{fig:intro}). Second, physical feasibility of individual trajectories does not imply reliable closed-loop execution. Tracking errors, model mismatch, and inconsistencies across successive plans can cause constraint violations even when individual plans are certified~\cite{zhang2026dipc,zhao2026factorgraph}. Both gaps become particularly pronounced at the limits of vehicle handling, where the tolerance for dynamic and tracking errors is extremely small.

Existing constraint-enforcement approaches for generative planners typically intervene during generation through guidance, projection, or barrier conditions~\cite{janner2022diffuser,christopher2024projected,xiao2025safediffuser}. These methods have been demonstrated mainly on maze navigation, obstacle avoidance, and robot locomotion, where the constraints act on the positions or states of the generated trajectory. Tire-force constraints, in contrast, are nonconvex and depend on trajectory derivatives, speed, and load transfer. Depending on the trajectory representation, small generation errors can be amplified into large errors in accelerations and tire-force demand, which such interventions do not directly address. Enforcing these constraints on noisy intermediate samples can also incur substantial computational costs and numerical instability. Alternatively, correcting only the final sample (terminal correction) avoids repeated intervention during generation, but a single correction succeeds more reliably when the generated samples are already close to the admissible set. Consequently, closing the first gap requires a representation in which generation errors remain small in dynamic quantities, a terminal correction that enforces the nonlinear constraints without disturbing the measured initial state, and training that moves the generator toward admissible samples. Moreover, existing methods are typically assessed by the constraint satisfaction of individual samples, so whether their certified plans translate into reliable driving at the handling limit remains unclear.

Based on this analysis, we design a generative planner for driving at the limits of handling that addresses both gaps. Its representation, terminal correction, and learning are designed to close the first gap. Because plan-level certification does not establish reliable execution, the planner is also verified in closed loop with the controller and the vehicle, which addresses the second gap. Our major contributions are as follows.
\begin{itemize}
\item We show that the trajectory representation determines the physical feasibility of generated plans by characterizing how coefficient errors propagate to accelerations and tire-force demand. Based on this analysis, we design a decorrelated, initial-state-constrained coefficient representation that preserves the measured pose and translational velocity by construction.
\item We design terminal projection and feasibility-aware learning around a differentiable, vehicle-specific feasibility model with inverse dynamics, per-wheel load transfer, load-sensitive friction ellipses, tire-contact road barriers, and power and steering limits. Terminal projection corrects the generated coefficients by a sequence of quadratic programs (QPs) without intervening in flow integration, and supervised learning (SL) with a friction penalty followed by reinforcement fine-tuning (RFT) moves the generator toward admissible samples.
\item We systematically evaluate the planner against 10 diffusion- and flow-based constraint-enforcement methods ported to a common backbone, feasibility model, and certification, in open loop, in closed-loop racing on training racetracks and an unseen racetrack, and in drifting. The closed-loop evaluation relates open-loop certification to driving outcomes and identifies plan consistency as a mechanism that makes certified plans executable.
\end{itemize}

The remainder of this paper is organized as follows. Section~\ref{sec:related} reviews related work, Section~\ref{sec:method} presents the problem formulation and the proposed method, Section~\ref{sec:exp} reports the experiments, and Section~\ref{sec:conclusion} concludes the paper.

\begin{figure*}[t]
\centering
\includegraphics[width=\textwidth]{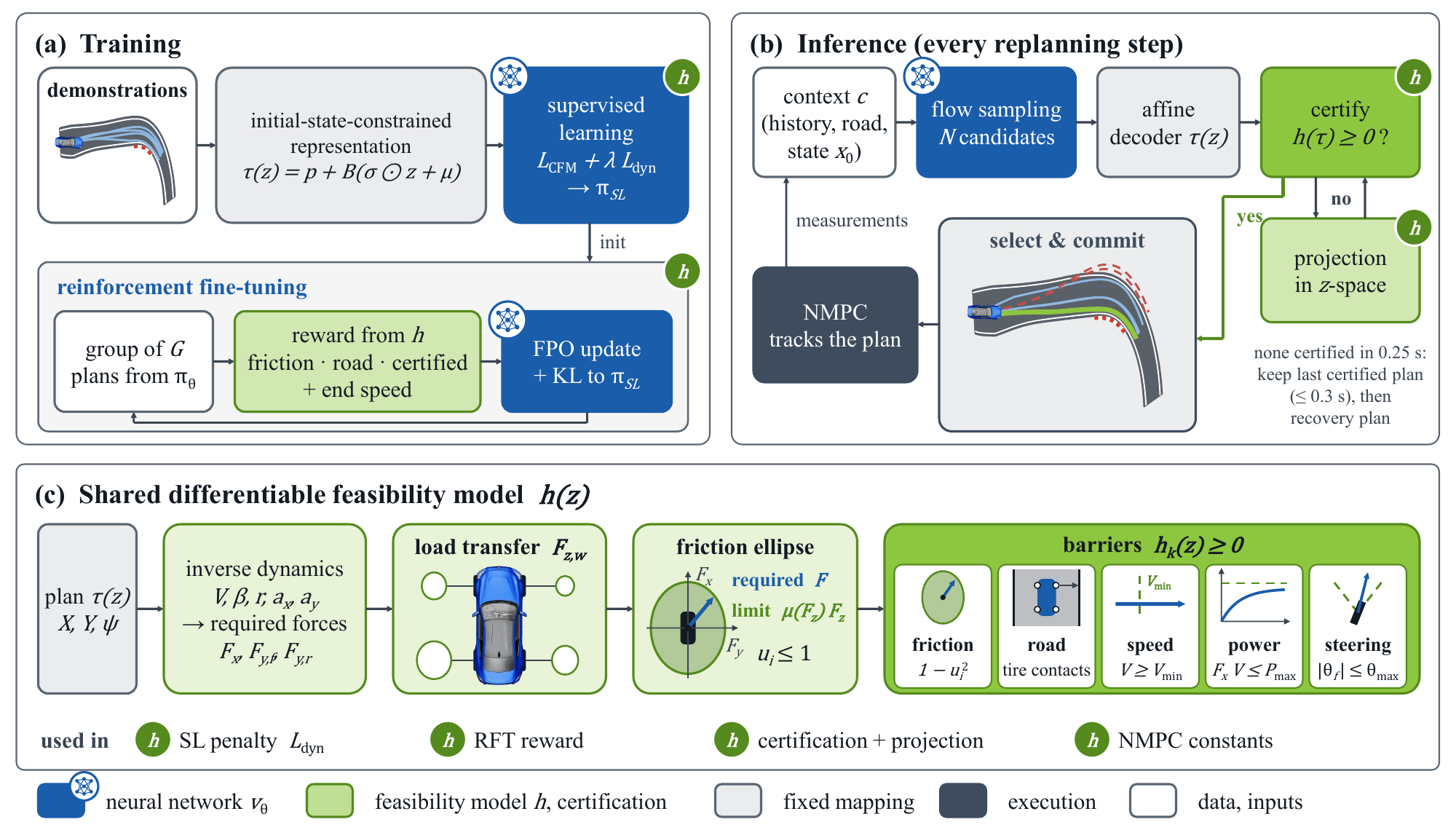}
\caption{Planner overview. (a)~Feasibility-aware SL and RFT. (b)~Candidate sampling, certification, projection, selection, and tracking by nonlinear model predictive control (NMPC). (c)~Vehicle-specific feasibility model yielding the friction, road, minimum-speed, power, and steering-authority barriers, used by the blocks marked $h$. Blue blocks with the network icon evaluate or update the neural velocity field $v_\theta$, green blocks denote the feasibility model and certification, light gray blocks fixed mappings (representation and decoder), dark gray blocks execution, and white blocks data and inputs.}
\label{fig:overview}
\end{figure*}

\section{Related Work}\label{sec:related}
\subsection{Generative Policies and Planners}
Diffusion models have been applied to trajectory planning~\cite{janner2022diffuser} and visuomotor control~\cite{chi2023diffusionpolicy}, and they form the action heads of generalist VLA models~\cite{black2024pi0,black2025pi05,nvidia2025gr00t}. In driving, DiffusionDrive~\cite{liao2025diffusiondrive} truncates diffusion for real-time planning. GoalFlow~\cite{xing2025goalflow} conditions flow matching on goal points, and the Diffusion Planner~\cite{zheng2025diffusionplanner} uses classifier guidance. AutoVLA~\cite{zhou2025autovla} tokenizes trajectories into feasible action primitives, whereas Alpamayo-R1~\cite{wang2025alpamayo} couples a reasoning vision-language model with a generative trajectory decoder. These planners target nominal traffic, where feasibility is approximated by kinematic limits or a discrete trajectory vocabulary. Recent planners incorporate vehicle dynamics through a differentiable interface to a learned model predictive controller~\cite{zhang2026dipc} or refine diffusion-generated goals with artificial potential fields~\cite{fan2026diffusionapf}. However, the relationship between trajectory representation, tire-force feasibility, and closed-loop execution at the handling limit remains insufficiently understood.

\subsection{Constraint Satisfaction in Diffusion and Flow Models}
Constraint-enforcement methods for diffusion and flow models fall into two categories. \emph{Sampling-time} methods modify the generation of a trained model, whereas \emph{training-time} methods change how the generator is trained. Among sampling-time methods, guidance~\cite{janner2022diffuser,zheng2025diffusionplanner} incorporates cost gradients without guarantees, while reflection~\cite{xie2024reflectedfm} and gauge maps~\cite{li2026gauge} constrain samples to simple or convex domains rather than nonconvex, speed-dependent friction and road sets. Projection and source-noise optimization address general or nonlinear equality constraints~\cite{christopher2024projected,benhamu2024dflow,cheng2025eci,utkarsh2025pcfm}. Other methods enforce constraints through control barrier function (CBF)-based denoising or flow integration~\cite{xiao2025safediffuser,yang2026safeflowmatcher,dai2025safeflow}, prescribed-time constraint enforcement~\cite{yang2025uniconflow}, virtual control inputs~\cite{huang2026sadflower}, or barrier-guided denoising for obstacle avoidance in miniature racing~\cite{ma2025codig}. In autonomous driving, Diffusion in Corridor~\cite{zhong2026corridor} embeds spatio-temporal corridor energies and a differentiable forward simulator into every denoising step. Projection-augmented diffusion incorporates dynamics constraints into trajectory optimization~\cite{chen2026padtro} without real-time amortization. Training-time methods improve feasibility through distribution-level dual training~\cite{khalafi2024dual} or differentiable barrier costs and negative demonstrations~\cite{chen2026conflow}, but they do not enforce the constraints on individual samples.

Our approach combines both categories. At training time, a friction penalty and RFT move the generator toward admissible samples as soft constraints. At sampling time, terminal projection enforces the constraints on the final sample, and certification checks the result before execution. The representation keeps generation errors small in accelerations, which limits the required terminal correction and addresses the sample-quality degradation reported for final-sample projection~\cite{christopher2024projected}. We also evaluate the ported methods in closed loop rather than by sample-level constraint satisfaction alone.

\subsection{Reinforcement Fine-Tuning of Diffusion and Flow Models}
Supervised training reproduces the demonstrations but cannot optimize objectives that are evaluated on complete generated samples, such as task rewards or constraint satisfaction. Reinforcement fine-tuning optimizes a pretrained generative model against such rewards. DDPO~\cite{black2024ddpo} and DPPO~\cite{ren2025dppo} treat denoising as a Markov decision process. Flow-GRPO~\cite{liu2025flowgrpo} injects noise to obtain likelihoods for policy gradients~\cite{shao2024grpo}. Flow policy optimization (FPO)~\cite{mcallister2025fpo} instead uses differences of flow-matching losses as a likelihood-free ratio. In driving, PlannerRFT~\cite{li2026plannerrft} fine-tunes diffusion planners in a closed-loop traffic simulator, and CARL-Diffusion~\cite{kang2026carl} fine-tunes a trajectory scorer by closed-loop reinforcement learning with a dual-clip group-relative objective while keeping the diffusion generator frozen. These rewards concern collisions, rules, and progress in nominal traffic. In contrast, we fine-tune the flow policy itself to improve raw-sample feasibility under tire-force and road constraints and evaluate its contribution separately from inference.

\subsection{Vehicle Control at the Limits of Handling}
At the limits of handling, the tires operate near saturation, so small errors in the planned motion or the control input can lead to loss of control. Controllers for this regime must therefore use the available tire forces fully while keeping the vehicle stable. This has been addressed through safe-envelope model predictive control (MPC)~\cite{beal2013envelope}, feedback--feedforward steering~\cite{kapania2015steering}, and combined stabilization and collision avoidance~\cite{funke2017collision}, including torque vectoring for evasive maneuvers at the limit of handling~\cite{bertipaglia2025torque}. Drift controllers operate around equilibria~\cite{hindiyeh2014drifting}, along general paths~\cite{goh2020drifting,baars2021control}, or track dynamic trajectories using physics-based NMPC~\cite{weber2024drifting,pacejka2012tire}. Learning-based approaches employ reinforcement learning~\cite{cai2020drifting}, diffusion-based dynamics parameterization~\cite{djeumou2024onemodel}, combined imitation and reinforcement learning~\cite{lee2025oversteer}, and generative drift planning~\cite{lee2026sideslip}. Autonomous racing stacks~\cite{betz2022edge} based on contouring control~\cite{liniger2015mpcc} or on minimum-curvature and minimum-time optimal control~\cite{heilmeier2020mincurv,christ2021mintime} require a reference line or track parameterization, while reinforcement learning achieves champion-level performance~\cite{wurman2022sophy,remonda2024acgym} with large interaction budgets but without constraint guarantees. Our planner requires no reference line, and its NMPC follows the formulation of~\cite{weber2024drifting}.

\section{Method}\label{sec:method}
Fig.~\ref{fig:overview} summarizes the approach. An initial-state-constrained coefficient representation (Section~\ref{sec:repr}) enables differentiable barrier evaluation (Section~\ref{sec:barriers}) and terminal projection without modifying flow integration. SL with a friction penalty and RFT (Sections~\ref{sec:sft} and~\ref{sec:rft}) move the generator toward admissible samples, so that terminal projection starts close to the admissible set. Candidate selection and plan commitment (Section~\ref{sec:cbf}) pass certified plans to the NMPC (Section~\ref{sec:exec}).

\subsection{Problem Statement and Flow Matching}\label{sec:prelim}
At each planning instant, the planner receives a context $c=(\bm o,\mathcal T,\bm x_0)$, which consists of a 2\,s history $\bm o$ of measured vehicle signals, an ego-frame road window $\mathcal T$ extending 450\,m ahead, and the measured state $\bm x_0$. It outputs a trajectory $\tau=\{(X_k,Y_k,\psi_k)\}_{k=0}^{n}$ of position and yaw angle with $n=60$ steps of $\Delta t=0.1$\,s. The trajectory must match the measured initial pose and translational velocity, require tire forces within the friction limits, keep the vehicle on the road, and be trackable in real time.

We adopt conditional flow matching as the generative framework. Let $\bm z_1\sim q$ denote data and $\bm z_0\sim\mathcal N(0,I)$ noise. Conditional flow matching~\cite{lipman2023flow,liu2023rectified} uses the interpolant $\bm z_t=(1-t)\bm z_0+t\bm z_1$, $t\in[0,1]$, and regresses a velocity field onto $\bm z_1-\bm z_0$:
\begin{equation}
\mathcal L_{\mathrm{CFM}}(\theta)=\E_{t,\bm z_0,\bm z_1,c}\big\|v_\theta(\bm z_t,t\mid c)-(\bm z_1-\bm z_0)\big\|_W^2,
\label{eq:cfm}
\end{equation}
where $c$ is the conditioning context and $W$ weights the regression loss. Samples are obtained by integrating $\dot{\bm z}=v_\theta$ with $S$ Euler steps.

\subsection{Initial-State-Constrained Trajectory Representation}\label{sec:repr}
Raw waypoints make feasibility hard to learn, because second differences of noisy waypoints yield large spurious accelerations, and generating full states and inputs forces the generator to reproduce many coupled channels. We therefore generate $\tau=[X,Y,\psi]\in\R^{(n+1)\times3}$ through the affine decoder
\begin{equation}
\begin{aligned}
\tau_q&=\bm p_q+\bm B_q(\bm\sigma_q\odot\bm z_{\cdot q}+\bm\mu_q),\\
q&\in\{X,Y,\psi\},\quad \bm B_q\in\R^{(n+1)\times K},
\end{aligned}
\label{eq:decoder}
\end{equation}
where $\bm z\in\R^{K\times3}$ are whitened coefficients with whitening parameters $\bm\sigma_q,\bm\mu_q$. The particular solution $p_k=(V_0\cos\beta_0\,t_k,\ V_0\sin\beta_0\,t_k,\ 0)$ moves with the measured speed $V_0$ and course $\beta_0$ in the request frame. The columns of $\bm B_q$ are the leading principal directions, obtained by principal component analysis (PCA), of the data residuals $\tau-\bm p$, restricted to the null space of the initial-state constraints.

\begin{proposition}[Initial pose and velocity consistency]\label{prop:init}
If the derivative operator $D_1$ of the inverse dynamics differentiates affine functions exactly, then every decoded trajectory satisfies $X_0=Y_0=\psi_0=0$, $(D_1X)_0=V_0\cos\beta_0$, and $(D_1Y)_0=V_0\sin\beta_0$, i.e., it starts with the measured position, yaw angle, and speed, and, for $V_0>0$, the measured course and sideslip (proof in Appendix~\ref{app:proofs}).
\end{proposition}
\noindent
The retained data modes limit high-frequency content, and jerk is bounded for bounded coefficients (Remark~\ref{rem:jerk} in Appendix~\ref{app:proofs}). Yaw rate, steering angle, and wheel speeds are not matched by the decoder. We generate the yaw angle, which is measured directly, and obtain the sideslip $\beta=\chi-\psi$ from the course $\chi$. Since heading and course are represented independently, the same representation covers grip driving and drifting. The velocity field attends over the $K$ coefficient tokens and, by cross-attention, over the encoded history and road window.

Through the affine decoder~\eqref{eq:decoder}, a coefficient error $\Delta\bm z_{\cdot q}$ becomes the acceleration error $\Delta\bm a_q=A_q\Delta\bm z_{\cdot q}$ with $A_q=D_2\bm B_q\Sigma_q$ and $\Sigma_q=\operatorname{diag}(\bm\sigma_q)$, and a zero-mean error with covariance $C_e$ gives $\E\|\Delta\bm a_q\|^2=\operatorname{tr}\big(A_qC_eA_q^\top\big)$. The acceleration error therefore depends on both the decoder and the distribution of the coefficient errors that the trained generator produces in these coordinates. An invertible change of coordinates alone would leave the physical error unchanged if the error covariance transformed accordingly. Differences arise because the generator is trained, weighted, and sampled in the chosen coordinates.

\subsection{Differentiable Inverse Dynamics and Feasibility Barriers}\label{sec:barriers}
Using banded Savitzky--Golay-type operators $D_0,D_1,D_2$ (local cubic least squares over $\pm3$ samples, shifted inward at the ends), we obtain from $\tau$ the speed $V$, course $\chi$, yaw rate $r$, yaw acceleration $\dot r$, sideslip $\beta=\chi-\psi$, and body-frame accelerations $a_x$ and $a_y$. With mass $m$, yaw inertia $I_z$, axle distances $a$, $b$ ($L=a+b$), center-of-gravity (CG) height $h_{\mathrm{cg}}$, drag $c_d$, and downforce coefficients $c_f$, $c_r$, the planar single-track inverse dynamics give the body-frame axle forces under a small-steering-angle approximation, with longitudinal-only aerodynamic drag:
\begin{align}
F_x&=m a_x+c_d V^2\cos\beta,\nonumber\\
F_{y,f}&=\tfrac{1}{L}\big(b\,m a_y+I_z\dot r\big),\quad F_{y,r}=\tfrac{1}{L}\big(a\,m a_y-I_z\dot r\big),\nonumber\\
F_{z,f}&=\tfrac{1}{L}\big(m g b-m a_x h_{\mathrm{cg}}\big)+c_fV^2,\nonumber\\
F_{z,r}&=\tfrac{1}{L}\big(m g a+m a_x h_{\mathrm{cg}}\big)+c_rV^2. \label{eq:invdyn}
\end{align}
The front lateral force is not rotated by the steering angle, and the yaw-moment term is faded linearly from zero to full strength between 1 and 3\,m/s. Drive force goes to the rear axle and braking is split by $\kappa_b$. Wheel loads include lateral transfer $\pm\tfrac12 k_i a_y$ and are floored at 100\,N. Each wheel has a load-sensitive friction ellipse, $\mu_{x,w}=D_x(F_{z,w}/F_{z0})^{\lambda_x-1}$ and likewise $\mu_{y,w}$, giving axle capacities $\bar F_{x,i}$, $\bar F_{y,i}$ by summing the respective wheel capacities $\mu_{x,w}F_{z,w}$ and $\mu_{y,w}F_{z,w}$ and the friction utilization
\begin{equation}
u_i=\sqrt{(F_{x,i}/\bar F_{x,i})^2+(F_{y,i}/\bar F_{y,i})^2},\qquad i\in\{f,r\},
\end{equation}
where $u_i=1$ is the modeled friction limit. Mass, geometry, brake bias, and tire coefficients are taken from the vehicle definition, whereas CG height, downforce, lateral transfer, and constant axle-load offsets added to $F_{z,f}$ and $F_{z,r}$ are fitted to measured wheel loads (Section~\ref{sec:exp-friction}, Table~\ref{tab:vehicle-nmpc}). The planner needs no slip-dependent tire curve, such as a brush or Magic Formula model~\cite{pacejka2012tire}, because the friction check depends on the modeled load-dependent peak friction, whereas the slip at which a force arises matters for tracking and is modeled in the NMPC (Section~\ref{sec:exec}).

At each waypoint $k$, the barrier vector $\bm h_k(\bm z)$ contains 5 groups. The friction barriers are $h^{\mathrm{fric}}_{i}=1-u_i^2$. The 8 road barriers are the signed distances of the 4 tire contact points to both road boundaries, with half-widths scaled by $m_r$ and distances normalized by the median half-width, and the road edge follows the simulator track-limit rule. The minimum-speed barrier is $h^{\mathrm{fwd}}=(V-V_{\min})/10$. The power barrier $h^{\mathrm{pow}}=1-\max(0,F_x)\,V/P_{\max}$ bounds the drive power by the power limit $P_{\max}$. The steering-authority barrier $h^{\mathrm{steer}}=1-(\theta_f/\theta_{\max})^2$ bounds the velocity angle of the front axle, $\theta_f=\operatorname{atan2}(V\sin\beta+a\,r,\,V\cos\beta)$, by $\theta_{\max}$, an approximate limit of the steering capability. The affine decoder and differentiable-almost-everywhere barrier operations enable direct differentiation with respect to $\bm z$. With $3K$ coefficients, their Jacobian is obtained in one batched pass, and all candidates are evaluated in parallel. The inverse dynamics, friction model, and barriers together form the \emph{feasibility model}.

\subsection{Feasibility-Aware Supervised Learning}\label{sec:sft}
The policy is first trained from scratch on demonstrations encoded as $\bm z_1$. Each coefficient is weighted in proportion to its variance, $W_{kq}\propto\sigma_{kq}^2$. Feasibility enters through the one-step estimate $\hat{\bm z}_1=\bm z_t+(1-t)v_\theta(\bm z_t,t\mid c)$:
\begin{align}
\mathcal L_{\mathrm{SL}}&=\mathcal L_{\mathrm{CFM}}+\lambda_{\mathrm{dyn}}\frac{\bar{\mathcal L}_{\mathrm{CFM}}}{\bar{\mathcal L}_{\mathrm{dyn}}}\mathcal L_{\mathrm{dyn}},\label{eq:sft}\\
\mathcal L_{\mathrm{dyn}}&=\E\Big[\frac{t^2}{n}\sum_k \max\big(0,u_k(\hat{\bm z}_1)-1\big)^2\Big],\nonumber
\end{align}
where $u_k=\max(u_{k,f},u_{k,r})$ is evaluated at interior waypoints $k=3,\ldots,n-3$, and $\bar{\mathcal L}$ are exponential moving averages without gradient, so that $\lambda_{\mathrm{dyn}}=1$ weighs both terms equally, and $t^2$ discounts uninformative high-noise estimates.

\subsection{Feasibility-Aware Reinforcement Fine-Tuning}\label{sec:rft}
\textbf{Objective.} For a context $c$, the policy $\pi_\theta(\bm z\mid c)$ samples a group of $G$ plans. Each plan receives the reward
\begin{equation}
\begin{aligned}
R(\bm z,c)={}&P(\bm z,c)/15-10\log\big(1+\sum_{k\ge1}\|[-\bm h_k]_+\|^2\big)\\
&-\mathbf 1[\text{plan not certified}]+\bar V_{\mathrm{end}}/10,
\end{aligned}
\label{eq:rft-reward}
\end{equation}
where $[\cdot]_+$ acts elementwise, $P$ is terminal track progress in meters and $\bar V_{\mathrm{end}}$ is the mean speed in m/s over the last second excluding the final 0.3\,s. The idealized reward-tilting objective is characterized in Appendix~\ref{app:proofs}.

\textbf{Advantages and optimization.} The advantage standardizes $R$ within the group~\cite{shao2024grpo}. Following FPO~\cite{mcallister2025fpo}, we draw $M$ pairs $(t_\ell,\bm\epsilon_\ell)$ and use the conditional flow-matching loss $\ell_\theta$ to form the ratio $r_\ell=\exp(\mathrm{clip}(\ell_{\theta_{\mathrm{old}}}-\ell_\theta,-\delta_{\mathrm{lr}},\delta_{\mathrm{lr}}))$. The loss
\begin{equation}
\mathcal L_{\mathrm{RFT}}=-\frac1M\sum_\ell\Phi(r_\ell,A)+\eta\,\E\big\|v_\theta-v_{\mathrm{SL}}\big\|^2
\end{equation}
applies proximal policy optimization (PPO) clipping~\cite{schulman2017ppo}, $\phi(r,A)=\min(rA,\mathrm{clip}(r,1\pm\varepsilon)A)$, with a dual clip $\Phi=\max(\phi,c_{\mathrm{dc}}A)$ for $A<0$~\cite{ye2020dualclip}. The second term, the velocity-field anchor, regularizes the velocity field toward the supervised one on the policy's own samples as a proxy for the Kullback--Leibler (KL) divergence term, and $\eta$ is adapted to keep this proxy at a target value.

\subsection{Inference: Certification, Projection, and Selection}\label{sec:cbf}
\textbf{Certification.} An admissible plan satisfies $\bm h_k\ge0$ throughout the horizon. To permit recovery from a violating initial state, let $g_{k,j}$ denote the minimum barrier row in group $j$ (friction, road, minimum speed, power, or steering authority). Recovery admissibility requires
\begin{equation}
\begin{aligned}
\bar g_{k,j}&=\begin{cases}\min(0,g_{0,j}),&t_k<T_{\mathrm{rec}},\\0,&t_k\ge T_{\mathrm{rec}},\end{cases}\\
g_{k,j}(\bm z)&\ge\bar g_{k,j}-\epsilon_{\mathrm{rec}},\quad k\ge1,
\end{aligned}
\label{eq:recovery}
\end{equation}
where $T_{\mathrm{rec}}=1$\,s and $\epsilon_{\mathrm{rec}}=10^{-3}$. If $g_{0,\mathrm{road}}<0$, the road group is instead unconstrained until re-entry within the horizon, after which it must remain at or above $-\epsilon_{\mathrm{rec}}$. The group-wise rule prevents growth of each group's worst violation up to tolerance, not growth of individual row violations. The initial values $g_{0,j}$ are evaluated on the measured vehicle state, including its measured accelerations, so that all candidates receive the same recovery bound. Finite, recovery-admissible plans are certified. Certification checks discrete waypoints under the vehicle model, with axle-level friction, tire-contact road, power, and steering-authority constraints, and therefore does not exclude between-sample or short-duration force violations. Trackability is assessed through execution.

\textbf{Terminal projection.} $N$ candidates are generated with $S$ Euler steps and evaluated in one batch. Candidates are processed least-violating first and corrected by Gauss--Newton steps
\begin{equation}
\begin{aligned}
\min_{\Delta\bm z,\ \bm s\ge0}\ &\|\Delta\bm z\|^2+w_s\|\bm s\|^2\\
\text{s.t.}\ \ &\bm h(\bm z)+J(\bm z)\,\Delta\bm z+\bm s\ge\bar{\bm h},
\end{aligned}
\label{eq:proj}
\end{equation}
where $J$ is the barrier Jacobian of Section~\ref{sec:barriers}. The stricter, row-wise projection target is
\begin{equation}
\begin{aligned}
\ell_{k,i}&=\begin{cases}\min(0,h_{0,i}),&1\le k<K_{\mathrm{rec}},\\0,&k\ge K_{\mathrm{rec}},\end{cases}\\
\bar h_{k,i}&=\ell_{k,i}+\epsilon_m,
\end{aligned}
\label{eq:projection-target}
\end{equation}
where $h_{0,i}$ is evaluated on the measured vehicle state, as $g_{0,j}$ in~\eqref{eq:recovery}, $K_{\mathrm{rec}}=T_{\mathrm{rec}}/\Delta t$, and $\epsilon_m=0.002$. Waypoint zero is excluded. For off-road starts, projection targets the row-wise bound before recovery and re-entry with clearance by $T_{\mathrm{rec}}$, whereas certification permits later re-entry. Only certified projections are accepted, and a certified raw candidate is retained if its correction fails certification. The correction norm in whitened coefficient space corresponds to a Mahalanobis metric induced by the retained PCA modes. Because the barriers are nonconvex, the step is backtracked until the squared violation of the target decreases. By the affine decoder, every projected plan still satisfies Proposition~\ref{prop:init} and the jerk bound of Remark~\ref{rem:jerk}. The projection stops when the plan is certified and meets the target, or when its iteration or time budget is reached. The time budget starts after sampling and batch evaluation and is checked between steps.

\textbf{Selection and plan commitment.} Half of the $N$ candidates are generated by re-noising the previous plan~\cite{meng2022sdedit}, which limits reference changes. Let $C$ denote the mean distance of a candidate to the executed plan over a continuity horizon of 3\,s. Among the certified candidates, plans that meet the projection target are preferred, then plans with $C$ below a continuity threshold of 0.5\,m, which avoids abrupt changes of the tracked reference, and among these the plan with the highest score, i.e., the terminal progress minus the penalties in Table~\ref{tab:implementation}, is selected.

\textbf{Failure.} If no candidate is certified within the budget, the planning cycle fails, and in open-loop evaluation the context counts as uncertified. In closed loop, the vehicle continues on the last certified plan for a bounded commitment interval. After that, or when no plan is active (e.g., at a standing start), the candidate with the smallest violation is executed as an uncertified \emph{recovery} plan without guarantee, and the percentage of driving time on such plans is reported (Section~\ref{sec:exp-closed}).

\subsection{Plan Execution}\label{sec:exec}\label{sec:model}\label{sec:nmpc}
\textbf{Vehicle model.} Following~\cite{weber2024drifting}, the NMPC uses a single-track model with wheel-speed dynamics, first-order load transfer, and a coupled brush tire. The state is $\bm x=[X,Y,\psi,V,\beta,r,\omega_f,\omega_r,\Delta F_z,\delta,T]$ and the input $\bm u=[\dot\delta,\dot T]$, and the wheel torque $T$ is split by drive layout and brake bias:
\begin{align}
m\dot V&=F_{xf}\cos(\delta-\beta)+F_{xr}\cos\beta\nonumber\\
&\quad-F_{yf}\sin(\delta-\beta)+F_{yr}\sin\beta-F_{\mathrm{res}},\nonumber\\
mV(\dot\beta+r)&=F_{xf}\sin(\delta-\beta)+F_{yf}\cos(\delta-\beta)\nonumber\\
&\quad-F_{xr}\sin\beta+F_{yr}\cos\beta,\nonumber\\
I_z\dot r&=a(F_{xf}\sin\delta+F_{yf}\cos\delta)-bF_{yr},\nonumber\\
J_i\dot\omega_i&=T_i-R_iF_{xi},\quad i\in\{f,r\},\nonumber\\
\Delta\dot F_z&=-k_z\big(\Delta F_z-\tfrac{h_{\mathrm{cg}}}{L}(F_{xr}+F_{xf}\cos\delta-F_{yf}\sin\delta)\big),
\end{align}
with resistance $F_{\mathrm{res}}$ and axle loads $F_{zf,zr}=F^0_{zf,zr}\mp\Delta F_z$. Each axle uses the coupled brush tire~\cite{pacejka2012tire}. With slip ratio $\kappa$, slip angle $\alpha$, and $\sigma=\sqrt{(C_x\kappa)^2+(C_\alpha\tan\alpha)^2}/(1+\kappa)$, the force magnitude is
\begin{equation}
\|\bm F\|=\begin{cases}\sigma-\frac{\sigma^2}{3\mu F_z}+\frac{\sigma^3}{27\mu^2F_z^2}, & \sigma\le3\mu F_z,\\ \mu F_z, & \text{otherwise},\end{cases}
\end{equation}
acting along the combined slip direction. Mass, geometry, brake bias, and CG height coincide with the planner model, and the tire friction coefficient is 1.25 with a linear load sensitivity (Table~\ref{tab:vehicle-nmpc}). For drifting, the tire stiffnesses, friction, and yaw inertia are identified from drift data (Appendix~\ref{app:drift}). At low speed, a kinematic bicycle model is blended in.

\textbf{Controller.} The NMPC tracks the latest time-stamped plan over a finite temporal horizon and, unlike a spatial formulation, remains well posed at standstill. A plan is discarded once it exceeds the maximum plan age of 2\,s. The cost penalizes pseudo-Huber lateral, along-track, and speed errors and quadratic heading, sideslip, yaw-rate, and input-rate terms. Since the planner replans every few hundred milliseconds from the measured pose, the NMPC executes the planned motion rather than acting as a second path follower. Speed and yaw rate are therefore weighted strongly and position and heading weakly, and the speed weight is front-loaded by $1+g\,e^{-t_k/\tau}$. The sideslip weight is low in grip driving and the largest weight in drifting. Actuator bounds are hard constraints. In grip driving, soft constraints add the stable handling envelope~\cite{beal2013envelope}, a vehicle friction circle, a rear-axle drive cap, and a power limit, of which the first three are disabled for drifting. The problem is discretized by Gauss--Radau collocation and solved by sequential quadratic programming (SQP) with HPIPM~\cite{frison2020hpipm} in acados~\cite{verschueren2022acados}, with the state predicted over the input--output delay and inputs applied at the control rate of 20\,Hz. Table~\ref{tab:vehicle-nmpc} lists the weights and bounds.

\section{Experiments}\label{sec:exp}
\begin{figure*}[t]
\centering
\subfloat[Friction utilization]{\includegraphics[scale=1.0]{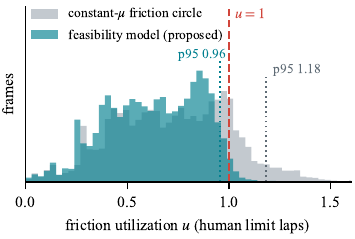}\label{fig:vehicle_a}}\hfill
\subfloat[g-g diagram at Spa]{\includegraphics[scale=1.0]{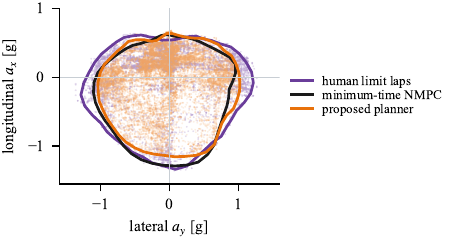}\label{fig:vehicle_b}}\hfill
\subfloat[Per-wheel loads]{\includegraphics[scale=1.0]{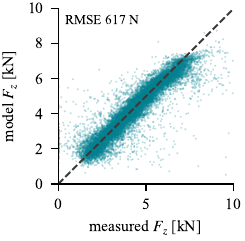}\label{fig:vehicle_c}}
\caption{Feasibility model and executed driving at Spa-Francorchamps. (a)~Friction utilization of the human limit laps under the feasibility model and under a friction circle with a constant friction coefficient per axle. (b)~Measured g-g diagram with 99th-percentile envelopes. (c)~Modeled versus measured per-wheel loads.}
\label{fig:vehicle}
\end{figure*}

Section~\ref{sec:exp-setup} describes the experimental setup. Section~\ref{sec:exp-enforce} compares the planner with constraint-enforcement methods in open and closed loop, Section~\ref{sec:exp-abl} presents ablations of the representation, the terminal correction, and the learning, and Section~\ref{sec:exp-drift} applies the planner to drifting.

\subsection{Setup}\label{sec:exp-setup}
\textbf{Simulator and dataset collection.} Experiments use Assetto Corsa with a BMW F82 M4 (rear-wheel drive, 278\,kW, semi-slick tires). The road comprises the asphalt and curb surfaces of the simulator's collision meshes without the run-off areas. For the training dataset, 20 demonstration laps without leaving the road or spinning were driven on each of 14 training racetracks with lap lengths of 3.6--7.0\,km, namely Spa-Francorchamps, Silverstone, Barcelona-Catalunya, Mugello, Imola, Monza, Red Bull Ring, Brands Hatch, Zandvoort, Vallelunga, Laguna Seca, Korea International Circuit, Inje Speedium, and Everland Speedway. Sampling these laps at 20\,Hz yields 778k contexts, each paired with the demonstrated future of its time step.
The contexts are grouped in time order into blocks of 2\,000 (about 100\,s), and every tenth block forms the validation set, which serves for checkpoint selection and open-loop evaluation. The N\"urburgring GP~(GT) racetrack (5.1\,km) is used neither for training nor for checkpoint selection and serves as the unseen racetrack. Open-loop results after RFT give the mean over 3 RFT seeds, with the standard deviation in Table~\ref{tab:learn}, and closed-loop runs use RFT seed~0.

\textbf{Metrics.} Following Section~\ref{sec:cbf}, a plan is \emph{certified} if it is recovery-admissible, and a planning cycle without a certified plan executes an uncertified \emph{recovery plan}. \textit{cert.} is the percentage of contexts with at least one certified plan among 16 raw samples in open loop and the percentage of planning cycles with a certified plan in closed loop. In open loop, raw samples are the uncorrected generator outputs, and $p_{\mathrm{raw}}$ and $\bar p$ are the percentages of certified raw samples and certified output plans. The percentages of plans that exceed the friction limit ($u{>}1$) or violate a road barrier (\textit{road}) are reported, and a plan whose correction returns non-finite values or positions beyond 1\,km is counted as diverged (\textit{div.}) and as violating both. The progress in 6\,s (\textit{prog.}), the average and final displacement errors from the demonstration (\textit{ADE}, \textit{FDE}), and the \textit{jerk} are averaged over the plans that did not diverge. In closed loop, \textit{rec.} is the percentage of driving time on a recovery plan, and \textit{exc.} and \textit{rst.} are the numbers of excursions and resets per 100\,km. An excursion is counted whenever 3 or more tires leave the road, and the car is reset when such a departure lasts longer than 5\,s, when it spins, or when it stops. An excursion followed by its reset counts as 1 incident. \textit{Speed} is the distance-averaged speed, and \textit{track.} is the 95th percentile (p95) of the lateral tracking error over on-road frames with a converged solver. \textit{Latency} is measured per output plan and reported as the median (p50) and the 99th percentile (p99), as detailed in Appendix~\ref{app:implementation}.

\textbf{Feasibility model.}\label{sec:exp-friction} All feasibility metrics rely on the feasibility model of Section~\ref{sec:barriers}, which was validated on human-driven laps at Spa-Francorchamps on which the driver intentionally pushed the vehicle to its limits. The modeled wheel loads matched the measured ones with a root-mean-square (RMS) error of 617\,N, against a standard deviation of 1\,550\,N (Fig.~\ref{fig:vehicle}c). The friction utilization $u$ computed from the measured accelerations reached 0.96 at p95 and 1.03 at p99, with the excess during short trail-braking transients (Fig.~\ref{fig:vehicle}a). A friction circle with a constant friction coefficient per axle gave 1.18 and 1.38 and would thus reject motions that the human driver executed.

\subsection{Comparison with Constraint-Enforcement Methods}\label{sec:exp-enforce}\label{sec:exp-closed}
\begin{table*}[t]
\centering
\caption{Open-Loop Test Results}
\label{tab:enforce}
\setlength{\tabcolsep}{2.4pt}\footnotesize
\resizebox{\textwidth}{!}{%
\begin{tabular}{lll|ccccccc|ccc|cc}
\toprule
 & & & \multicolumn{7}{c|}{Training racetracks (validation blocks)} & \multicolumn{3}{c|}{Unseen racetrack} & \multicolumn{2}{c}{Latency [ms]}\\
Family & Method & Constraint enforcement & $\bar p$\,[\%]\,$\uparrow$ & $u{>}1$\,[\%]\,$\downarrow$ & road\,[\%]\,$\downarrow$ & div.\,[\%]\,$\downarrow$ & prog.\,[m]\,$\uparrow$ & ADE\,[m]\,$\downarrow$ & jerk\,[m/s$^3$]\,$\downarrow$ & $\bar p$\,[\%]\,$\uparrow$ & $u{>}1$\,[\%]\,$\downarrow$ & road\,[\%]\,$\downarrow$ & p50\,$\downarrow$ & p99\,$\downarrow$\\
\midrule
-- & None (raw samples) & -- & 42.8 & 13.1 & 49.8 & 0 & 210.4 & 0.79 & 6.1 & 36.9 & 9.2 & 58.8 & 16 & 127\\
\midrule
\multirow{3}{*}{Diffusion} & Cost Guidance~\cite{janner2022diffuser,zheng2025diffusionplanner} & barrier gradient at every step & 27.1 & 59.6 & 67.4 & 51.0 & 215.6 & 0.78 & 6.6 & 30.3 & 61.3 & 65.4 & 269 & 387\\
 & SafeDiffuser~\cite{xiao2025safediffuser} & CBF-QP at every step & 2.7 & 4.3 & 97.3 & 0 & 197.0 & 14.78 & 7.5 & 3.5 & 6.4 & 96.5 & 23\,587 & 27\,351\\
 & Projected Diffusion~\cite{christopher2024projected} & projection at every step & 84.2 & 15.0 & 18.6 & 12.3 & 216.9 & 19.44 & 495 & 80.1 & 19.5 & 21.5 & 298 & 3\,495\\
\midrule
\multirow{8}{*}{Flow matching} & D-Flow~\cite{benhamu2024dflow} & optimization of the source noise & 94.7 & 6.6 & 22.7 & 0 & 210.4 & 0.82 & 6.9 & 92.4 & 9.2 & 25.8 & 289 & 1\,581\\
 & ECI~\cite{cheng2025eci} & extrapolate--correct--interpolate & 93.9 & 0.8 & 7.0 & 0.8 & 209.1 & 1.30 & 6.1 & 97.5 & 0.0 & 6.2 & 1\,252 & 2\,011\\
 & PCFM~\cite{utkarsh2025pcfm} & projection of the predicted final sample & 96.9 & 1.2 & 4.7 & 0.6 & 208.9 & 1.74 & 32.5 & 99.0 & 0.2 & 5.1 & 4\,423 & 8\,148\\
 & SafeFlow~\cite{dai2025safeflow} & CBF-QP on the velocity ($t\ge0.5$) & 71.9 & 27.0 & 30.3 & 25.4 & 181.0 & 11.55 & 95.8 & 67.8 & 31.4 & 33.6 & 133\,131 & 300\,130\\
 & SafeFlowMatcher~\cite{yang2026safeflowmatcher} & prediction--correction with CBF & 40.8 & 21.3 & 47.7 & 0 & 210.5 & 0.81 & 6.1 & 35.9 & 16.0 & 55.9 & 7\,376 & 15\,703\\
 & UniConFlow~\cite{yang2025uniconflow} & QP with prescribed-time barriers & 24.6 & 30.9 & 69.1 & 6.1 & 206.9 & 15.21 & 22.5 & 27.1 & 26.6 & 69.5 & 374 & 858\\
 & SAD-Flower~\cite{huang2026sadflower} & virtual control, CBF and Lyapunov function & 53.3 & 21.1 & 38.5 & 3.5 & 206.3 & 11.30 & 9.6 & 52.9 & 21.1 & 43.0 & 2\,373 & 4\,401\\
\cmidrule{2-15}
 & \textbf{Ours} & learning + terminal projection & 95.3 & 1.6 & 7.0 & 0 & 209.8 & 2.39 & 6.2 & 97.7 & 2.3 & 5.5 & 65 & 348\\
\bottomrule
\end{tabular}}
\end{table*}

\begin{figure}[t]
\centering
\includegraphics[width=\columnwidth]{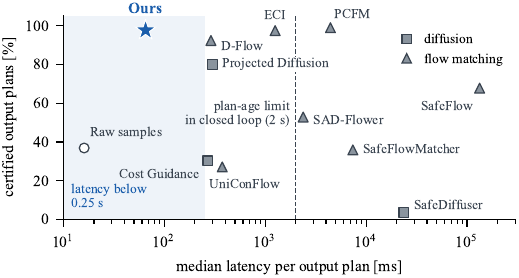}
\caption{Percentage of certified output plans versus median latency per output plan on the unseen racetrack (Table~\ref{tab:enforce}).}
\label{fig:tradeoff}
\end{figure}

\begin{table*}[t]
\centering
\caption{Closed-Loop Test Results}
\label{tab:closed}
\setlength{\tabcolsep}{2.4pt}\footnotesize
\resizebox{\textwidth}{!}{%
\begin{tabular}{l|cccccc|cccccc|cc}
\toprule
 & \multicolumn{6}{c|}{Training racetracks (14)} & \multicolumn{6}{c|}{Unseen racetrack} & \multicolumn{2}{c}{Latency [ms]}\\
Method & cert.\,[\%]\,$\uparrow$ & rec.\,[\%]\,$\downarrow$ & exc.\,$\downarrow$ & rst.\,$\downarrow$ & speed\,[km/h]\,$\uparrow$ & track.\,[m]\,$\downarrow$ & cert.\,[\%]\,$\uparrow$ & rec.\,[\%]\,$\downarrow$ & exc.\,$\downarrow$ & rst.\,$\downarrow$ & speed\,[km/h]\,$\uparrow$ & track.\,[m]\,$\downarrow$ & p50\,$\downarrow$ & p99\,$\downarrow$\\
\midrule
NMPC, min.-time line (reference) & -- & -- & 0.9 & 0.1 & 122.7 & -- & -- & -- & 0 & 0 & 118.2 & -- & -- & --\\
\midrule
\multicolumn{15}{l}{\emph{Compared methods (SL$_0$ generator)}}\\
None (raw samples) & 36.3 & 30.9 & 233 & 39.1 & 105.7 & 0.11 & 28.5 & 35.9 & 302 & 91.4 & 87.8 & 0.11 & 21 & 30\\
Projected Diffusion~\cite{christopher2024projected} & 90.5 & 1.4 & 114 & 93.5 & 90.9 & 1.41 & 91.4 & 0.4 & 116 & 78.8 & 91.7 & 1.50 & 266 & 2\,493\\
D-Flow~\cite{benhamu2024dflow} & 97.8 & 3.9 & 14.7 & 3.5 & 121.3 & 0.96 & 93.8 & 16.1 & 88.0 & 39.1 & 102.6 & 3.01 & 86 & 1\,497\\
ECI~\cite{cheng2025eci} & 94.3 & 1.0 & 82.3 & 325 & 60.4 & 4.68 & 97.6 & 0.6 & 83.2 & 1\,356 & 24.1 & 5.07 & 1\,573 & 2\,686\\
SafeFlowMatcher~\cite{yang2026safeflowmatcher}, 8 steps & 40.7 & 59.3 & 121 & 20.6 & 112.3 & 0.34 & 36.3 & 64.5 & 233 & 79.1 & 93.8 & 0.52 & 207 & 419\\
UniConFlow~\cite{yang2025uniconflow} & 22.9 & 79.8 & 525 & 324 & 71.2 & 5.18 & 24.0 & 78.9 & 743 & 456 & 49.7 & 4.12 & 494 & 894\\
\midrule
\multicolumn{15}{l}{\emph{Proposed planner and its variants (Sections~\ref{sec:exp-inf} and~\ref{sec:exp-learn})}}\\
\textbf{SL$_1$ + RFT, projection + selection} & 99.7 & 0.6 & 4.7 & 0.3 & 115.9 & 0.21 & 99.9 & 0.1 & 0 & 0 & 110.7 & 0.18 & 81 & 378\\
SL$_0$, projection + selection & 99.6 & 0.7 & 6.9 & 0.2 & 115.5 & 0.23 & 99.8 & 0.4 & 0 & 0 & 110.4 & 0.33 & 84 & 389\\
SL$_1$ + RFT, CBF + selection & 96.8 & 5.0 & 10.0 & 1.3 & 116.7 & 0.19 & 96.2 & 6.1 & 104 & 2.5 & 112.7 & 0.25 & 57 & 382\\
SL$_0$, single-sample projection & 97.0 & 2.7 & 44.4 & 15.7 & 113.0 & 0.10 & 97.6 & 1.8 & 31.2 & 12.8 & 109.4 & 0.09 & 38 & 143\\
\bottomrule
\end{tabular}}
\end{table*}

This comparison evaluates whether the proposed planner produces certified plans at a latency suitable for online planning and whether these plans are executed reliably in closed loop. The planner is compared with 10 diffusion- and flow-based constraint-enforcement methods. For a controlled comparison, the compared methods are ported to the same flow-matching backbone, feasibility model, and certification, with diffusion denoising replaced by Euler flow steps, and they return 1 plan per call (Appendix~\ref{app:baselines}). Each compared method is called 4 times per context and the proposed planner once, and $\bar p$ is taken over all calls. They use the generator trained by SL without the friction penalty (SL$_0$, $\lambda_{\mathrm{dyn}}=0$), whereas the proposed planner uses the generator trained with the friction penalty (SL$_1$, $\lambda_{\mathrm{dyn}}=1$) and then fine-tuned by RFT (SL$_1$ + RFT).

\textbf{Open loop.} The proposed planner achieved a certification comparable to that of the best compared methods at a latency lower by 1--2 orders of magnitude (Table~\ref{tab:enforce}, Fig.~\ref{fig:tradeoff}). On the unseen racetrack, it certified 97.7\% of its output plans at a median latency of 65\,ms. ECI and PCFM certified 97.5\% and 99.0\% at 1\,252 and 4\,423\,ms, D-Flow 92.4\% at 289\,ms, and the remaining methods at most 80.1\%. The advantage stems from the terminal projection rather than from the generator or the number of candidates, as it persisted with the SL$_0$ generator and with a single projected sample in the ablation study (Section~\ref{sec:exp-abl}). Methods that impose barrier conditions on intermediate samples through gradients or CBF-based QPs struggled with the nonconvex tire-force constraints. Cost Guidance and SafeFlow diverged on 51.0\% and 25.4\% of the plans, and SafeDiffuser violated a road barrier in 97.3\% of its plans. The proposed planner deviated more from the demonstrations than the raw samples (ADE of 2.39 versus 0.79\,m). This deviation is expected, because 25.0\% of the demonstrated plans on the training racetracks exceed the modeled friction limit at one or more waypoints (Fig.~\ref{fig:rft}), so reproducing them exactly would require inadmissible tire forces.

\begin{figure*}[t]
\centering
\subfloat[Spa-Francorchamps (training racetrack)]{\includegraphics[width=0.495\textwidth]{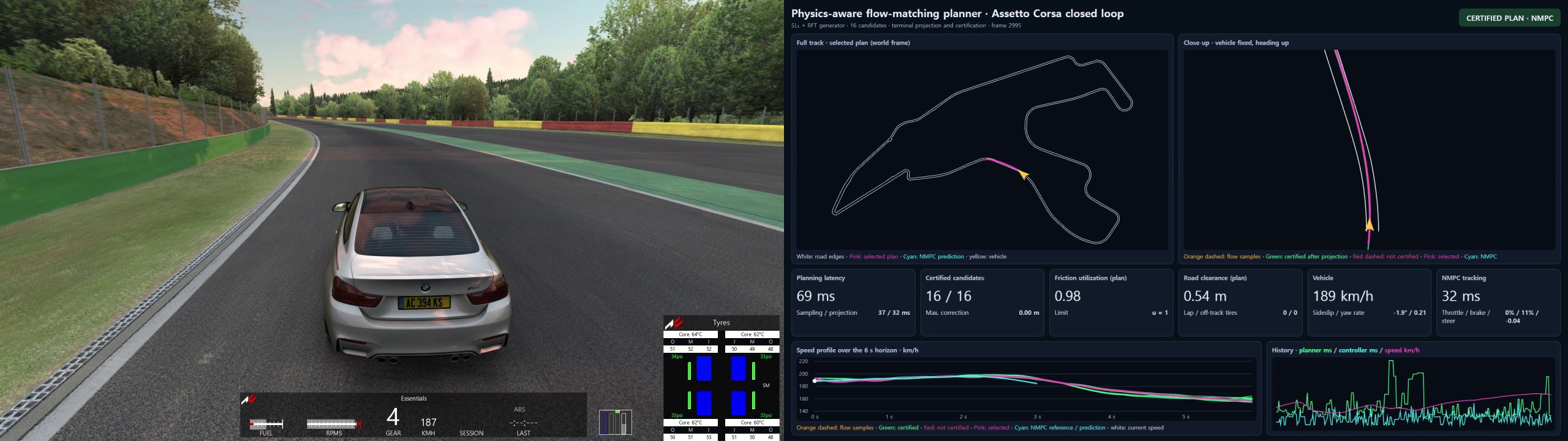}\label{fig:video_a}}\hfill
\subfloat[Mugello (training racetrack)]{\includegraphics[width=0.495\textwidth]{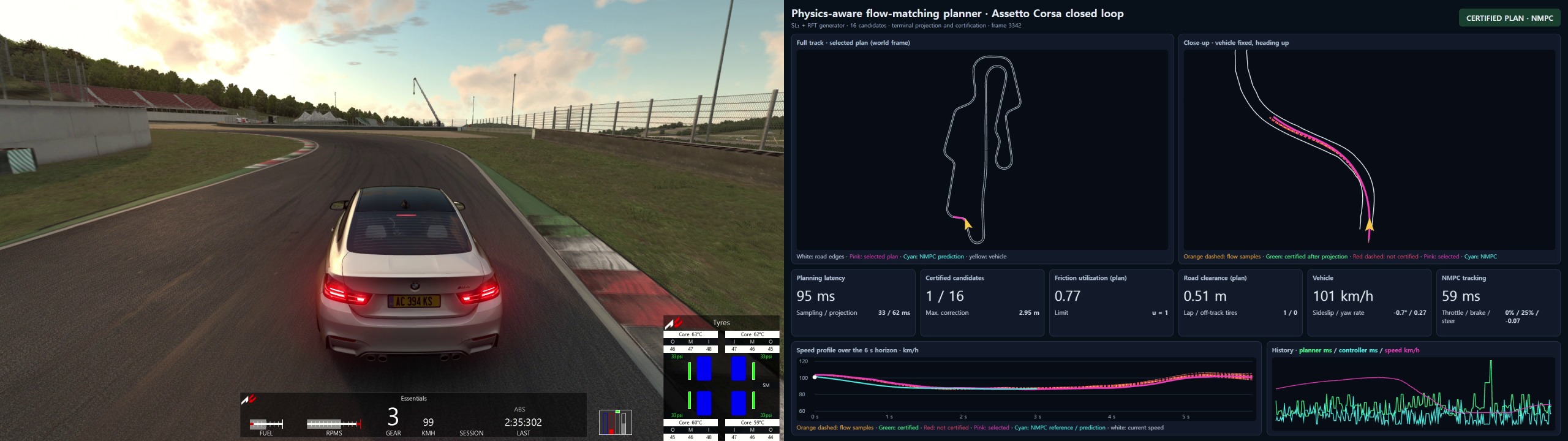}\label{fig:video_b}}\\[2pt]
\subfloat[N\"urburgring GP (GT) (unseen racetrack)]{\includegraphics[width=0.495\textwidth]{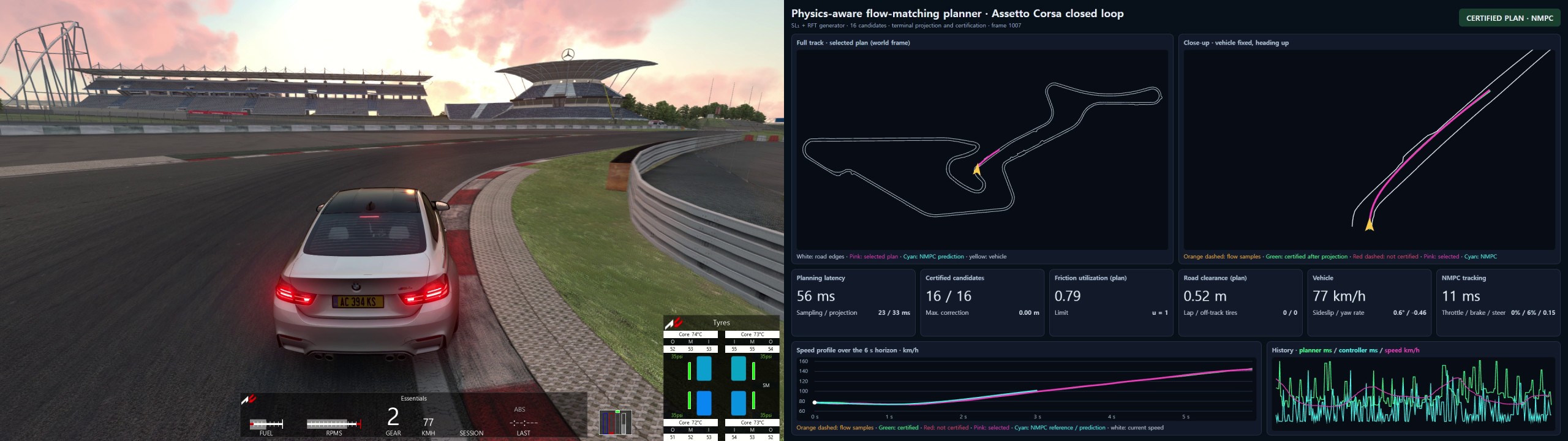}\label{fig:video_c}}\hfill
\subfloat[Drifting at Magione (BMW E92 M3)]{\includegraphics[width=0.495\textwidth]{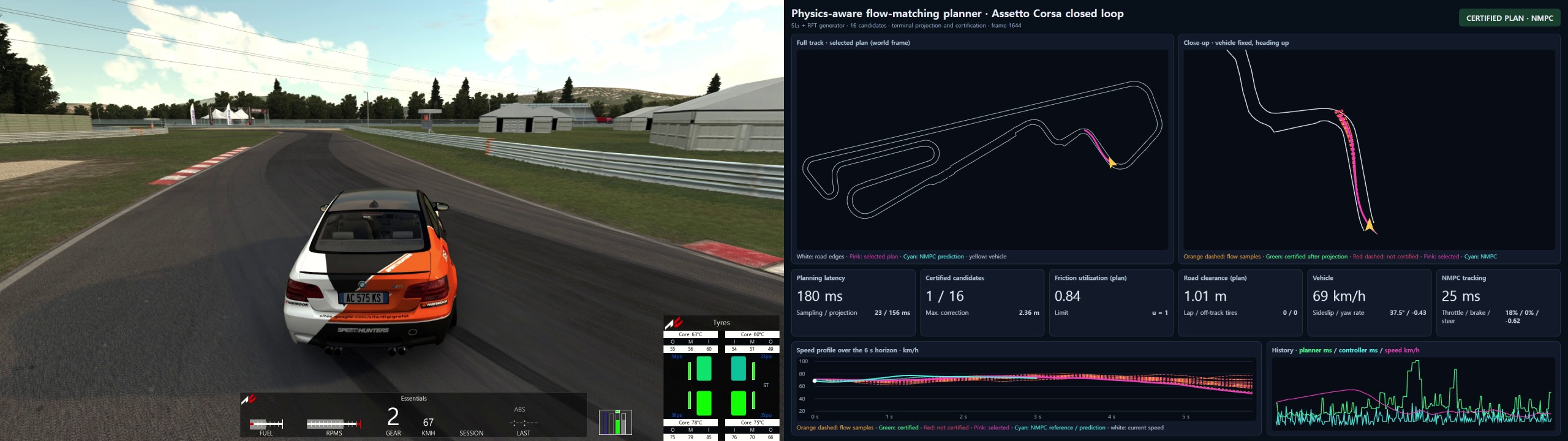}\label{fig:video_d}}
\caption{Closed-loop driving with the proposed planner. Each panel shows the simulator on the left and the planner state on the right, with the flow samples, certified candidates, selected plan, and NMPC prediction on the road, the planned speed profile, and the planning latency. A video with 1 lap on each of the 15 racetracks and drifting at Magione is available at \protect\ttUrl{https://youtu.be/Uy2wsY_yqm8}.}
\label{fig:video}
\end{figure*}

\textbf{Closed loop.} Methods with a median latency below the maximum plan age of 2\,s were run in closed loop, except Cost Guidance, which diverged at standstill. Only the proposed planner drove both the training racetracks and the unseen racetrack almost without resets (Table~\ref{tab:closed}). It had a certified plan in 99.7\% and 99.9\% of the planning cycles and incurred 1 reset in 384\,km on the training racetracks and none in 26\,km on the unseen racetrack. D-Flow drove faster on the training racetracks (121.3 versus 115.9\,km/h) but incurred 3.5 and 39.1 resets per 100\,km on the 2 sets of racetracks. Projected Diffusion and ECI had certified plans in more than 90\% of the cycles yet incurred 79--1\,356 resets per 100\,km, and the remaining methods had certified plans in fewer than 41\% of the cycles. A high certification rate was thus necessary but not sufficient for reliable driving. Compared with an NMPC tracking a minimum-time line~\cite{christ2021mintime}, which serves as a speed reference, the proposed planner reached a p95 executed friction utilization of 0.84 versus 0.91, and its best lap times were 5.4\% longer on average (Fig.~\ref{fig:vehicle}b and Fig.~\ref{fig:video}).

\subsection{Ablation Studies}\label{sec:exp-abl}
The ablations isolate the contributions of the trajectory representation, the terminal correction and candidate selection, and the feasibility-aware learning. Tables~\ref{tab:repr}--\ref{tab:learn} report open-loop ablation results on the same contexts, which isolate each component from the feedback of the closed loop. The variants of the terminal correction and the generator were also run in closed loop (Table~\ref{tab:closed}), because their open-loop certification did not predict closed-loop reliability.

\subsubsection{Trajectory Representation}\label{sec:exp-repr}
\begin{table}[t]
\centering
\caption{Ablation: Trajectory Representation}
\label{tab:repr}
\setlength{\tabcolsep}{2.2pt}\footnotesize
\resizebox{\columnwidth}{!}{%
\begin{tabular}{lccccccc}
\toprule
Representation & ADE\,$\downarrow$ & FDE\,$\downarrow$ & $|\Delta v_0|$\,$\downarrow$ & Jerk\,$\downarrow$ & $u{>}1$\,$\downarrow$ & $p_{\mathrm{raw}}$\,$\uparrow$ & cert.\,$\uparrow$\\
 & [m] & [m] & [m/s] & [m/s$^3$] & [\%] & [\%] & [\%]\\
\midrule
Waypoints $(X,Y)$ & 1.19\,/\,2.22 & 2.31 & 3.43 & 33.1\,/\,33.1 & 99.5\,/\,99.8 & 1.8\,/\,2.6 & 14.8\,/\,20.7\\
Control rates & 10.03\,/\,11.90 & 34.77 & 0.03 & 12.7\,/\,12.1 & 39.7\,/\,33.6 & 4.8\,/\,4.1 & 16.4\,/\,13.3\\
\midrule
\multicolumn{8}{l}{\emph{Coefficients, $K=15$ per channel:}}\\
PCA, no initial-state constr. & 0.98\,/\,2.37 & 2.25 & 0.39 & 6.1\,/\,5.5 & 15.6\,/\,12.5 & 34.0\,/\,36.0 & 50.6\,/\,44.5\\
B-spline & 0.88\,/\,2.27 & 2.14 & 0 & 36.7\,/\,49.6 & 97.0\,/\,98.0 & 2.0\,/\,1.7 & 7.6\,/\,5.5\\
DCT & 0.94\,/\,2.43 & 2.33 & 0 & 75.4\,/\,82.1 & 99.6\,/\,100.0 & 0.2\,/\,0.0 & 0.6\,/\,0.0\\
B-spline, decorrelated & 0.88\,/\,2.61 & 2.27 & 0 & 6.0\,/\,5.2 & 15.0\,/\,12.1 & 43.4\,/\,45.1 & 62.9\,/\,56.2\\
Proposed (PCA) & 0.79\,/\,2.53 & 2.13 & 0 & 6.1\,/\,5.6 & 13.1\,/\,9.2 & 42.8\,/\,36.9 & 63.9\,/\,49.2\\
\bottomrule
\end{tabular}}
\par\vspace{2pt}{\footnotesize\raggedright Value pairs give training racetracks\,/\,unseen racetrack, and single values refer to the training racetracks.\par}
\end{table}

This ablation examines which property of the representation keeps generated plans admissible. Table~\ref{tab:repr} compares the raw samples of SL$_0$ generators trained identically with waypoints, control rates, and coefficient bases of $K=15$ functions per channel. Waypoints set the yaw angle to the course angle, and control rates are integrated through the model of Section~\ref{sec:exec} and conditioned on the mean speed and sideslip of the demonstrated future. The B-spline and discrete cosine transform (DCT) bases use uniform cubic B-splines or cosines, constrained to the same initial-state null space and orthonormalized. The decorrelated B-spline rotates the B-spline basis within the same span to the principal axes of the training coefficients. After standardization with the statistics of the training blocks, the coefficients of PCA and the decorrelated B-spline are uncorrelated, whereas those of the conventional B-spline and DCT are correlated. All representations use the same rule for the loss weights $W$, evaluated with their own coefficient variances.

The results support three conclusions. First, coefficients avoid the error propagation of direct outputs. Waypoints amplified generation errors through differentiation, and 99.5\% of their samples exceeded the friction limit, whereas control rates accumulated errors through integration and reached an FDE of 34.77\,m. Second, the decorrelation of the coefficients, rather than the choice of basis, determines admissibility. The conventional and decorrelated B-splines span the same functions and reach the same ADE of 0.88\,m, yet 97.0\% of the conventional samples exceeded the friction limit, against 15.0\% after decorrelation, and their certification rates were 7.6\% and 62.9\%. The DCT behaved like the conventional B-spline, and the ordering held on the unseen racetrack. A low displacement error therefore does not make the generated accelerations admissible, as analyzed in Section~\ref{sec:repr}. The decorrelated B-spline matched PCA in friction exceedance and certified more samples on the unseen racetrack (45.1\% versus 36.9\%), and PCA is retained for its lower ADE. Third, the initial-state constraint is required. Without it, the initial speed deviated by 0.39\,m/s from the measurement, and the certification rate fell from 63.9\% to 50.6\%.

\subsubsection{Terminal Correction and Candidate Selection}\label{sec:exp-inf}
\begin{table}[t]
\centering
\caption{Ablation: Terminal Correction and Selection}
\label{tab:enforce-abl}
\setlength{\tabcolsep}{2.0pt}\footnotesize
\resizebox{\columnwidth}{!}{%
\begin{tabular}{lcccccc}
\toprule
Variant & $\bar p$\,[\%]\,$\uparrow$ & $u{>}1$\,[\%]\,$\downarrow$ & road\,[\%]\,$\downarrow$ & prog.\,[m]\,$\uparrow$ & jerk\,[m/s$^3$]\,$\downarrow$ & p50\,[ms]\,$\downarrow$\\
\midrule
\textbf{Ours} & 95.3\,/\,97.7 & 1.6 & 7.0 & 209.8 & 6.2 & 65\\
\midrule
single sample, no selection & 95.5\,/\,98.4 & 1.2 & 5.9 & 211.1 & 6.0 & 19\\
single-sample projection, SL$_0$ & 95.9\,/\,97.7 & 0.6 & 5.7 & 208.8 & 6.1 & 35\\
CBF correction, 0.25\,s & 88.3\,/\,79.7 & 2.3 & 14.8 & 212.7 & 6.3 & 38\\
CBF correction, 2\,s & 91.4\,/\,88.3 & 3.9 & 10.9 & 212.3 & 6.5 & 38\\
CBF correction, SL$_0$ & 82.8\,/\,75.8 & 7.0 & 14.1 & 210.8 & 6.6 & 60\\
\bottomrule
\end{tabular}}
\par\vspace{2pt}{\footnotesize\raggedright Value pairs give training racetracks\,/\,unseen racetrack, and single values refer to the training racetracks. p50 is measured on the unseen racetrack.\par}
\end{table}

This ablation examines whether the terminal projection and the candidate selection are each required (Table~\ref{tab:enforce-abl}). The variants use the SL$_1$ + RFT generator, except those marked SL$_0$, and replace the projection with a CBF correction or apply it to a single sample.

The terminal projection is required for a high certification rate. Replacing projection~\eqref{eq:proj} with a CBF correction~\cite{ames2019cbf,yang2026safeflowmatcher} (Appendix~\ref{app:baselines}) under the same generator, candidates, and selection reduced the certified output plans from 95.3\% and 97.7\% to 88.3\% and 79.7\%, and a budget of 2\,s instead of 0.25\,s raised them only to 91.4\% and 88.3\%. In closed loop, the CBF variant spent 5.0\% instead of 0.6\% of the time on recovery plans and incurred 1.3 instead of 0.3 resets per 100\,km (Table~\ref{tab:closed}).

Candidate selection and plan commitment are required for reliable execution, although they do not raise the open-loop certification. Projecting a single SL$_1$ + RFT sample without selection certified 95.5\% and 98.4\% of its plans at 19\,ms, as many as the full procedure. With the SL$_0$ generator, single-sample projection (Appendix~\ref{app:baselines}), which further omits backtracking and plan commitment, certified 95.9\% and 97.7\%, more than the 93.8\% and 96.9\% of the proposed procedure with the same generator (Table~\ref{tab:learn}). In closed loop, however, it incurred 15.7 resets per 100\,km, against 0.2 for the proposed procedure (Table~\ref{tab:closed}). A certified plan therefore does not suffice for reliable execution, because consecutive plans must also remain consistent, which the continuity threshold of the selection and the plan commitment enforce.

\subsubsection{Feasibility-Aware Learning}\label{sec:exp-learn}
\begin{table}[t]
\centering
\caption{Ablation: Learning Stages}
\label{tab:learn}
\setlength{\tabcolsep}{2.4pt}\footnotesize
\resizebox{\columnwidth}{!}{%
\begin{tabular}{lcccccc}
\toprule
Training & cert.\,[\%]\,$\uparrow$ & $p_{\mathrm{raw}}$ [\%]\,$\uparrow$ & $u{>}1$ [\%]\,$\downarrow$ & road [\%]\,$\downarrow$ & prog.\,[m]\,$\uparrow$ & $\bar p$ [\%]\,$\uparrow$\\
\midrule
SL$_0$ & 63.9\,/\,49.2 & 42.8\,/\,36.9 & 13.1\,/\,9.2 & 49.8\,/\,58.8 & 210.4 & 93.8\,/\,96.9\\
SL$_1$ & 63.9\,/\,54.3 & 48.8\,/\,45.5 & 4.7\,/\,4.2 & 50.0\,/\,54.0 & 204.5 & 93.8\,/\,96.1\\
SL$_0$ + RFT & 80.7\,/\,57.1 & 68.4$\pm$0.4\,/\,47.1$\pm$1.4 & 3.9\,/\,4.2 & 31.3\,/\,53.4 & 206.3 & 93.8\,/\,96.4\\
SL$_1$ + RFT & 80.5\,/\,61.1 & 68.3$\pm$0.5\,/\,52.8$\pm$0.8 & 2.3\,/\,2.9 & 31.9\,/\,47.4 & 206.7 & 95.3\,/\,97.7\\
\bottomrule
\end{tabular}}
\par\vspace{2pt}{\footnotesize\raggedright Value pairs give training racetracks\,/\,unseen racetrack, and single values refer to the training racetracks. The columns up to prog.\ refer to the raw samples, and $\bar p$ to the output plans after projection and selection, evaluated as in Table~\ref{tab:enforce-abl}.\par}
\end{table}

\begin{figure*}[t]
\centering
\subfloat[]{\includegraphics[scale=.94]{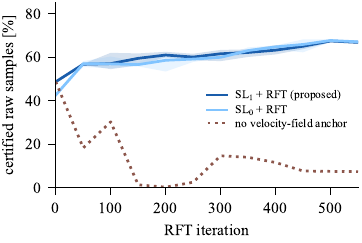}\label{fig:rft_a}}\hfill
\subfloat[]{\includegraphics[scale=.94]{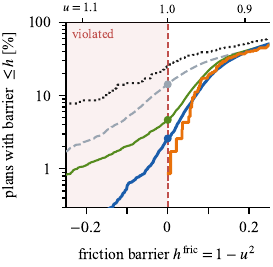}\label{fig:rft_b}}\hfill
\subfloat[]{\includegraphics[scale=.94]{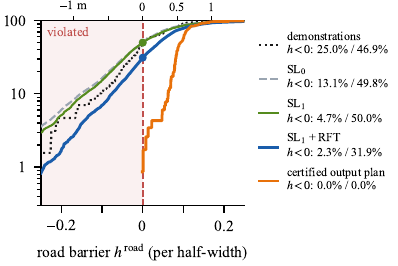}\label{fig:rft_c}}
\caption{RFT on the training racetracks. (a)~Raw-sample certification during RFT, with the mean and range over 3 seeds for the SL initializations and seed 0 for the variant without the velocity-field anchor. (b)~Smallest friction barrier $h^{\mathrm{fric}}=1-u^2$ and (c)~smallest road barrier over the horizon, as the cumulative percentage of plans on a log scale. The road barrier is in units of the road half-width, with meters at the median half-width on the top axis. Plans with $h<0$ violate the model, and the legend gives their percentage as friction\,/\,road.}
\label{fig:rft}
\end{figure*}

This ablation examines how the friction penalty and RFT change the generator. Table~\ref{tab:learn} compares the generators trained by SL$_0$ and SL$_1$, each with and without subsequent RFT, by their raw samples and by their output plans after projection and selection.

Both learning stages moved the raw samples toward the admissible set (Table~\ref{tab:learn}, Fig.~\ref{fig:rft}). The friction penalty reduced friction exceedance from 13.1\% to 4.7\%, and RFT raised the percentage of certified raw samples from 48.8\% to 68.3\% and reduced road violations from 50.0\% to 31.9\%, with similar gains from the SL$_0$ initialization. Without the velocity-field anchor, RFT collapsed to 1.4\% certified raw samples (Fig.~\ref{fig:rft}a).

Learning reduces the reliance on the terminal correction rather than raising the output certification. After projection and selection, the output certification rose only from 93.8\% with SL$_0$ to 95.3\% with SL$_1$ + RFT, whereas the percentage of contexts with at least one certified raw sample rose from 63.9\% to 80.5\%. With the weaker CBF correction, the same change in the generator raised the output certification more, from 82.8\% and 75.8\% to 88.3\% and 79.7\% (Table~\ref{tab:enforce-abl}). In closed loop, SL$_1$ + RFT reduced the excursions on the training racetracks from 6.9 to 4.7 per 100\,km and the tracking error on the unseen racetrack from 0.33 to 0.18\,m (Table~\ref{tab:closed}).

\subsection{Drifting beyond the Limits of Handling}\label{sec:exp-drift}
This experiment examines whether the planner transfers to driving beyond the limits of handling, where the rear tires are saturated and the sideslip angle lies far outside the stable envelope, so that the feasibility model and the learning are tested outside the regime of the racing experiments. The planner was retrained for a BMW E92 M3 on street tires at Magione (2.5\,km) from 39\,min of human drifting (23 laps, 46k contexts, $|\beta|>10^\circ$ in 38\% of the frames), with the representation, feasibility model, terminal projection, and selection unchanged and the remaining settings in Appendix~\ref{app:drift}.

The feasibility model remained accurate in this regime, and RFT made the generated plans more admissible without suppressing the drift. The wheel-load RMS error was 650\,N, and the friction utilization on the drift laps was 0.95 at p95 and 1.01 at p99. RFT raised the percentage of certified raw samples from 41.6\% to 63.2\%, while 46.7\% of the planned states remained above $|\beta|=10^\circ$, against 47.1\% after SL.

In closed loop, RFT made drifting substantially more reliable, and the vehicle kept drifting. The SL generator completed 3 of 10 laps cleanly, whereas SL + RFT completed 9 of 10 laps cleanly with 1 reset. RFT reduced the excursions from 88 to 12 per 100\,km and the median sideslip tracking error during drifting from $7.1^\circ$ to $4.7^\circ$. After RFT, certified plans were available in 98.2\% of the cycles, and the sideslip angle exceeded $10^\circ$ in every corner.

\section{Conclusion}\label{sec:conclusion}
This paper presented a physics-aware flow-matching planner for driving at the limits of vehicle handling, which combines a decorrelated, initial-state-constrained trajectory representation, terminal projection with a differentiable, vehicle-specific feasibility model, and feasibility-aware SL and RFT. Among 10 constraint-enforcement methods, it was the only planner that combined high certification, a latency suitable for online planning, and closed-loop driving almost without resets, and it transferred to drifting with the same planner structure. The experiments showed that the trajectory representation, rather than the displacement accuracy, determines whether generated plans demand admissible tire forces, that feasibility-aware learning reduces the reliance on the terminal correction, and that certified plans must also remain consistent across planning cycles to be executed reliably.

These results indicate that generative trajectory planners can account for physical feasibility when their representation, correction, and learning are built around the dynamics of the system. Because the planner generates a fixed-dimensional coefficient vector and checks it against a differentiable feasibility model, the same representation and terminal projection can serve as the action decoder of a VLA model, so that trajectories conditioned on perception and language account for the physical limits of the vehicle. Such decoders would allow generalist models, which have mainly been evaluated in low-speed everyday driving, to be deployed where the available tire forces are severely constrained, such as on slippery roads and in emergency maneuvers. The approach applies to any system for which a differentiable feasibility model is available, and its guarantees are bounded by the accuracy of that model. Integrating it with perception-conditioned VLA models and validating it on real vehicles would be the next steps.

\appendices
\section{Proofs}\label{app:proofs}
\subsection{Trajectory Representation}

\begin{proof}[Proof of Proposition~\ref{prop:init}]
For each channel $q\in\{X,Y,\psi\}$, let $C_q$ be the matrix of initial-state constraints used to build the basis. For the position channels, $C_X=C_Y=[\bm e_0^\top;\ (D_1)_{0,:}]$ constrains the value and the discrete slope at $k=0$, and $C_\psi=\bm e_0^\top$ constrains the initial yaw angle. By construction, the columns of $\bm B_q$ are orthonormal vectors of $\ker C_q$, so $C_q\bm B_q=0$. From~\eqref{eq:decoder},
\[
C_q\,\tau_q(\bm z)=C_q\,\bm p_q+C_q\bm B_q(\bm\sigma_q\odot\bm z_{\cdot q}+\bm\mu_q)=C_q\,\bm p_q
\]
for every $\bm z$. The particular solution has $p_{X,k}=V_0\cos\beta_0\,t_k$, $p_{Y,k}=V_0\sin\beta_0\,t_k$, and $p_{\psi,k}=0$ with $t_0=0$. Its values at $k=0$ are all $0$. Since $p_X,p_Y$ are affine in $t$ and $D_1$ differentiates affine functions exactly, $(D_1p_X)_0=V_0\cos\beta_0$ and $(D_1p_Y)_0=V_0\sin\beta_0$. Therefore $X_0=Y_0=0$, $\psi_0(\bm z)=0$, $(D_1X)_0=V_0\cos\beta_0$, and $(D_1Y)_0=V_0\sin\beta_0$. The speed is $\sqrt{(D_1X)_0^2+(D_1Y)_0^2}=V_0$, the course is $\chi_0=\operatorname{atan2}(\sin\beta_0,\cos\beta_0)=\beta_0$ for $V_0>0$, and the sideslip is $\chi_0-\psi_0=\beta_0$.
\end{proof}

\begin{remark}[Jerk bound]\label{rem:jerk}
Let $D_3$ be a third-derivative operator that annihilates affine functions. Then $D_3\bm p_q=0$, and
\[
\|D_3\tau_q(\bm z)\|_\infty\le\|D_3\bm B_q\|_{\infty\leftarrow2}\big(\|\bm\sigma_q\|_\infty\|\bm z_{\cdot q}\|_2+\|\bm\mu_q\|_2\big).
\]
The inequality gives a uniform jerk bound only over bounded coefficient sets and does not establish a uniform bound over unrestricted samples. The constant depends on the retained data modes.
\end{remark}

\subsection{Reinforcement Fine-Tuning}
The idealized RFT objective of Section~\ref{sec:rft} is
\begin{equation}
J(\theta)=\E_{c}\Big[\E_{\pi_\theta}\big[R(\bm z,c)\big]-\eta\,\mathrm{KL}\big(\pi_\theta(\cdot\mid c)\,\|\,\pi_{\mathrm{SL}}(\cdot\mid c)\big)\Big].
\end{equation}
\begin{proposition}[Feasibility-tilted optimum]\label{prop:tilt}
For a fixed context $c$, let $\eta>0$, let $R$ be finite almost surely under $\pi_{\mathrm{SL}}$, and assume $0<Z(c)=\E_{\pi_{\mathrm{SL}}}[\exp(R/\eta)]<\infty$ and $\E_{\pi_{\mathrm{SL}}}[|R|\exp(R/\eta)]<\infty$. The conditional objective is uniquely maximized among $\pi\ll\pi_{\mathrm{SL}}$ with $\E_\pi|R|<\infty$ and finite KL divergence by
\begin{equation}
\pi^\star(\bm z\mid c)=\pi_{\mathrm{SL}}(\bm z\mid c)\exp\!\big(R(\bm z,c)/\eta\big)/Z(c).
\label{eq:tilt}
\end{equation}
Hence $\mathrm{supp}\,\pi^\star=\mathrm{supp}\,\pi_{\mathrm{SL}}$. If constants $r_1>r_0$ exist such that $R\ge r_1$ almost surely on an event $\mathcal F$ and $R\le r_0$ almost surely on its complement, then $\pi^\star(\mathcal F)\ge\pi_{\mathrm{SL}}(\mathcal F)$.
\end{proposition}

\begin{proof}[Proof of Proposition~\ref{prop:tilt}]
Fix $c$ and write $\pi_0=\pi_{\mathrm{SL}}(\cdot\mid c)$. With $\pi^\star$ as in~\eqref{eq:tilt}, for any admissible $\pi\ll\pi_0$,
\[
\E_\pi[R]-\eta\,\mathrm{KL}(\pi\|\pi_0)=\eta\log Z(c)-\eta\,\mathrm{KL}(\pi\|\pi^\star),
\]
which follows by substituting $\log\pi_0=\log\pi^\star-R/\eta+\log Z$ into the KL term. The integrability assumptions ensure that the tilted distribution belongs to the admissible class, since its log density ratio is $R/\eta-\log Z(c)$. Since $\mathrm{KL}\ge0$ with equality if and only if $\pi=\pi^\star$, the maximizer is unique and equals $\pi^\star$. Because $\exp(R/\eta)\in(0,\infty)$ almost everywhere, $\pi^\star$ and $\pi_0$ are mutually absolutely continuous, so the supports coincide. For the event $\mathcal F$, write $q=\pi_0(\mathcal F)$. Then
\[
\pi^\star(\mathcal F)=\frac{\E_{\pi_0}[e^{R/\eta}\mathbf 1_{\mathcal F}]}{\E_{\pi_0}[e^{R/\eta}]}\ge\frac{q\,e^{r_1/\eta}}{q\,e^{r_1/\eta}+(1-q)\,e^{r_0/\eta}}\ge q.
\]
The first inequality holds because the ratio $a/(a+b)$ increases in $a$ and decreases in $b$, with $a=\E_{\pi_0}[e^{R/\eta}\mathbf 1_{\mathcal F}]\ge qe^{r_1/\eta}$ and $b=\E_{\pi_0}[e^{R/\eta}\mathbf 1_{\mathcal F^c}]\le(1-q)e^{r_0/\eta}$. The second holds since $r_1>r_0$.
\end{proof}

\section{Implementation Settings}\label{app:implementation}
Latency is measured per output plan on 32 contexts of the unseen racetrack on an NVIDIA RTX~3090 GPU. Table~\ref{tab:implementation} lists the settings of the representation, network, learning, and inference of the proposed planner, and Table~\ref{tab:vehicle-nmpc} lists the vehicle parameters of the feasibility model and the NMPC weights and bounds for grip driving. The settings that differ for drifting are given in Appendix~\ref{app:drift}.

\begin{table}[t]
\centering
\caption{Implementation Settings of the Proposed Planner}
\label{tab:implementation}
\footnotesize
\setlength{\tabcolsep}{3pt}
\begin{tabular}{@{}p{0.58\columnwidth}p{0.39\columnwidth}@{}}
\toprule
Setting & Value \\
\midrule
\multicolumn{2}{@{}l}{\emph{Representation and barriers}}\\
Modes per channel $K$; time step & 15; 0.1\,s \\
Minimum speed $V_{\min}$; road scale $m_r$ & 1\,m/s; 1 \\
Half wheelbase; half track & 1.406\,m; 0.80\,m \\
\midrule
\multicolumn{2}{@{}l}{\emph{Network}}\\
Width; heads; encoder/flow layers & 128; 4; 2/4 \\
History; road features per point & 11; 8 \\
\midrule
\multicolumn{2}{@{}l}{\emph{Learning}}\\
SL epochs; exponential moving average decay; gradient clip & 128; 0.99; norm 1 \\
RFT group; contexts per iteration & 16; 128 \\
RFT iterations; FPO draws $M$ & 550; 8 \\
PPO; dual; log-ratio clip & 0.05; 3; 1 \\
Optimizer; learning rate & AdamW; $5\cdot10^{-5}$, cosine \\
Epochs; minibatch; early stop & 3; 256; clip fraction $>0.2$ \\
Anchor weight $\eta$: initial; target; factor & 0.1; 0.05; 1.5 \\
\midrule
\multicolumn{2}{@{}l}{\emph{Inference and execution}}\\
Candidates $N$; Euler steps $S$ & 16; 4 \\
Projection steps; budget & $\le5$; 0.25\,s \\
Slack weight; QP solver & $10^4$; OSQP \\
Backtracking factors & $1,\tfrac12,\tfrac14,\tfrac18$ \\
Warm-started candidates; re-noise time & half; 0.6 \\
Sideslip penalty (grip) & $10\operatorname{mean}_k[(\beta_k/0.3)^2]$ \\
Continuity penalty; threshold; horizon & $2C$; 0.5\,m; 3\,s \\
Commitment interval; maximum plan age & 0.3\,s; 2\,s \\
NMPC stages; control rate & $30\times0.1$\,s; 20\,Hz \\
CBF ablation: steps (open; closed loop) & 5; 8 \\
CBF ablation: $\alpha$; $\gamma$; $\rho$ & 1; 5; 0.5 \\
\bottomrule
\end{tabular}
\end{table}

\begin{table}[t]
\centering
\caption{Vehicle and NMPC Parameters for Grip Driving (BMW M4; Same NMPC Settings on All Racetracks)}
\label{tab:vehicle-nmpc}
\footnotesize
\setlength{\tabcolsep}{3pt}
\begin{tabular}{@{}p{0.55\columnwidth}p{0.42\columnwidth}@{}}
\toprule
Parameter & Value \\
\midrule
\multicolumn{2}{@{}l}{\emph{Feasibility model (vehicle definition; $^\dagger$fitted to wheel loads)}}\\
Mass $m$; yaw inertia $I_z$ & 1647\,kg; 3383\,kg\,m$^2$ \\
Axle distances $a$; $b$ & 1.350\,m; 1.462\,m \\
CG height $h_{\mathrm{cg}}^\dagger$; brake fraction $\kappa_b$ & 0.429\,m; 0.71 \\
Drag $c_d$; downforce $c_f^\dagger$; $c_r^\dagger$ [kg/m] & 0.410; $-0.063$; 0.269 \\
Axle-load offsets$^\dagger$ (front; rear) & 163.4\,N; 553.2\,N \\
Lateral transfer $k_f^\dagger$; $k_r^\dagger$ & 484.2\,kg; 368.6\,kg \\
Peak friction $D_x$; $D_y$ & 1.30; 1.28 \\
Nominal load $F_{z0}$ (front; rear) & 3362\,N; 3419\,N \\
$\lambda_x$, $\lambda_y$ (front; rear) & 0.893, 0.829; 0.902, 0.841 \\
Power limit $P_{\max}$; front-axle angle $\theta_{\max}$ & 278\,kW; $26.7^\circ$ \\
\midrule
\multicolumn{2}{@{}l}{\emph{NMPC}}\\
Weights: lateral; along-track; heading & 1; 0.1; 2 \\
Weights: speed; sideslip; yaw rate & 5; 5; 20 \\
Weights: steering, torque rate; terminal & 15, $2\cdot10^{-8}$; 5 \\
Speed front-loading $g$; $\tau$ & 4; 0.5\,s \\
Huber scales: lateral; along-track; speed & 2.5\,m; 2\,m; 3\,m/s \\
Steering bound; rate bound & 0.4654\,rad; 0.8\,rad/s \\
Drive torque bound & $\min(8000\,\mathrm{N\,m},\,\mu F^0_{z,r}R_r)$ \\
Brake torque; torque-rate bound & 6000\,N\,m; $2\cdot10^4$\,N\,m/s \\
Tire friction $\mu$; load slope & 1.25; $-2.6\cdot10^{-5}$\,N$^{-1}$ \\
Envelope: $|rV|$; rear slip angle & $\le\mu g$; $\le0.12$\,rad \\
Friction circle; power limit & radius $\mu g$; 278\,kW \\
Slack weight; SQP iterations & $10^3$; $\le10$ \\
Integrator; input--output delay & Gauss--Radau IIA; 0.03\,s + solve \\
\bottomrule
\end{tabular}
\end{table}

\subsection{Drifting}\label{app:drift}
Identifying the tire stiffnesses, friction coefficients, yaw inertia, and steering ratio from the drift laps~\cite{weber2024drifting} improved the NMPC yaw-acceleration $R^2$ from $-0.78$ with the M4 parameters to $0.80$. The controller allows large rear slip and uses the driver's full steering range and rate limits, and sideslip and yaw rate receive the two largest tracking weights. RFT retains the velocity-field anchor and drops the progress and end-speed rewards, and candidate selection omits the sideslip penalty. The minimum-speed barrier is combined with $1-(\beta/70^\circ)^2$ by taking their minimum, where $70^\circ$ is the 99.9th percentile of the human data. The power and steering-authority barriers use $P_{\max}=207$\,kW and $\theta_{\max}=55^\circ$. Runs start with warm tires, and a spin is defined by $|\beta|>95^\circ$.

\section{Settings of the Compared Methods}\label{app:baselines}
All prior methods use the common coefficient-space SL$_0$ generator. All methods share the network, noise, barriers $\bm h$ with lower bounds of the recovery rule, the barrier Jacobian in coefficient space, and the certification. Methods defined for equality constraints use Gauss--Newton steps on the violated rows, and QPs are solved by OSQP. Cost Guidance, SafeDiffuser, and Projected Diffusion replace each denoising step with a flow Euler step (20, 256, and 20 steps, respectively), and clean-sample quantities use $\hat{\bm z}_1=\bm z_t+(1-t)v_\theta$. Trust regions, correction caps, and gain caps are disabled. The settings below follow the original papers, using their planning or navigation benchmark where several are reported. Values marked $^\ast$ are not given in the respective paper and are our choice.
\begin{itemize}
\item \emph{Cost Guidance}~\cite{janner2022diffuser}: 20 steps, scale 0.1, 2 gradient steps per step, no guidance in the last 2 steps. Gradient of the squared barrier violation of the one-step clean estimate.
\item \emph{SafeDiffuser}~\cite{xiao2025safediffuser}: robust-safe variant, CBF-QP at each of 256 steps (Maze2D), linear class-$\mathcal K$ function $\alpha(b)=b^\ast$.
\item \emph{Projected Diffusion}~\cite{christopher2024projected}: projection after each of 20$^\ast$ steps, up to 5 Gauss--Newton iterations.
\item \emph{D-Flow}~\cite{benhamu2024dflow}: L-BFGS with strong-Wolfe line search on the source noise, midpoint solver with 6 function evaluations, no regularizer, 20$^\ast$ iterations.
\item \emph{ECI}~\cite{cheng2025eci}: 100 steps, 1 mixing iteration, resampling at every step.
\item \emph{PCFM}~\cite{utkarsh2025pcfm}: 100 steps, 1 Gauss--Newton projection per step, no relaxed penalty ($\lambda=0$, the default), final projection until convergence (at most 50 iterations).
\item \emph{SafeFlow}~\cite{dai2025safeflow}: adaptive Dormand--Prince integration (initial step $10^{-3}$), CBF-QP for $t\ge0.5$ with $\phi_0=1$ and $\phi_1(t)=1+4t^3$ ($t<0.9$), $1/(1-t)$. Terminal projection filter. Wall-time limit 300\,s$^\ast$ per plan.
\item \emph{SafeFlowMatcher}~\cite{yang2026safeflowmatcher}: Maze2D settings, 1 prediction step, 256 correction steps (8 in closed loop, Table~\ref{tab:baseline-sensitivity}), $\alpha=2$, $(\delta,\epsilon,\rho)=(0.01,0.5,0.9)$, relaxation $w_t=200(1-e^{3(t/t_w-1)})$ for $t\le t_w=0.99$. One QP over all barrier rows instead of one per waypoint, since the tire-force barriers couple neighboring waypoints.
\item \emph{UniConFlow}~\cite{yang2025uniconflow}: 13 steps (car-racing benchmark), prescribed-time zeroing reference $\bar g(t)=\bar g(0)e^{c_g-c_g/(1-t)}$ with $\bar g(0)=2g(\tau_0)$ per barrier, $\phi_{\mathrm{PT}}=1/(1-t)^2$, $c_g=0.5^\ast<c_{\mathrm{PT}}=1$. The Lyapunov term vanishes in our representation. No terminal cross-entropy-method refinement$^\ast$.
\item \emph{SAD-Flower}~\cite{huang2026sadflower}: 100 steps, QP for $t\ge T_0=0.5^\ast$ with $\phi(t)=c/(1-t)^2$, $c=0.5$. The Lyapunov (dynamic-consistency) term vanishes in our representation.
\item \emph{CBF correction} (ablation): at each correction step $\xi\in[0,1]$, $\bm z\leftarrow\bm z+\Delta\xi[\alpha(1-\xi)v_\theta(\bm z,1\mid c)+\Delta\bm u]$, where $\Delta\bm u$ is the minimum velocity correction that satisfies $\dot h\ge-\gamma\,\mathrm{sign}(h)|h|^{\rho}$ for each nearly active barrier. Steps and gains are given in Table~\ref{tab:implementation}.
\item \emph{Single-sample projection} (ablation): up to 5 Gauss--Newton steps after sampling, without the backtracking, selection, and plan commitment of the proposed planner.
\end{itemize}

\begin{table}[t]
\centering
\caption{Sensitivity of the Compared Constraint-Enforcement Methods}
\label{tab:baseline-sensitivity}
\footnotesize
\begin{tabular}{@{}p{0.30\columnwidth}p{0.64\columnwidth}@{}}
\toprule
Setting & Observed outcome \\
\midrule
Guidance scale 0.01--1 & Context certification at most 56\%; smaller scales: 26--43\% diverged, 39--56\% friction violations. \\
SafeDiffuser gain $10\times$ & Context certification 92\% (training), 96\% (unseen); 12--15\% friction violations; jerk 12--29\,m/s$^3$; 256 QP steps. \\
SafeDiffuser gains 100, 1000 & 9\% and nearly all plans diverged, respectively; jerk 164--198\,m/s$^3$ at gain 100. \\
SafeFlowMatcher 8, 32, 64, 256 steps & 40--41\% sample certification; 8 steps used in closed loop. \\
\bottomrule
\end{tabular}
\end{table}

\section*{Acknowledgments}
This work was supported by the Ministry of Trade, Industry and Resources (MOTIR) grant funded by the Korea government (No. RS-2025-25451359).

\bibliographystyle{IEEEtran}
\bibliography{refs}

\begin{IEEEbiography}
[{\includegraphics[width=1in,height=1.25in,clip,keepaspectratio]{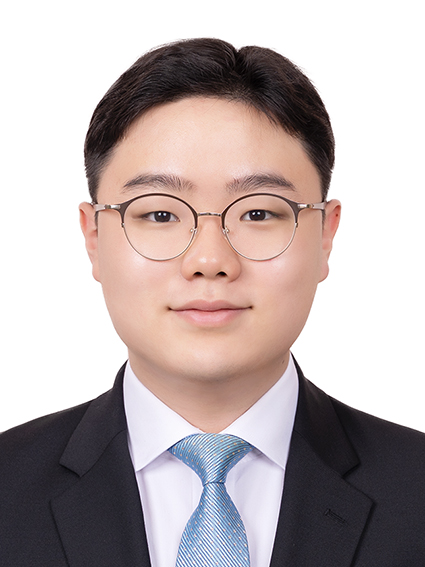}}]{Seokjun Lee} received a B.S. degree from the Department of Mechanical Engineering, Ulsan National Institute of Science and Technology (UNIST), Ulsan, South Korea, in 2023. He is currently enrolled in the Integrated M.S. and Ph.D. program at the CCS Graduate School of Mobility, Korea Advanced Institute of Science and Technology (KAIST), Daejeon, South Korea. His research interests include end-to-end autonomous driving, autonomous driving at the limits of handling, reinforcement learning, and vehicle dynamics.
\end{IEEEbiography}

\begin{IEEEbiography}
[{\includegraphics[width=1in,height=1.25in,clip,keepaspectratio]{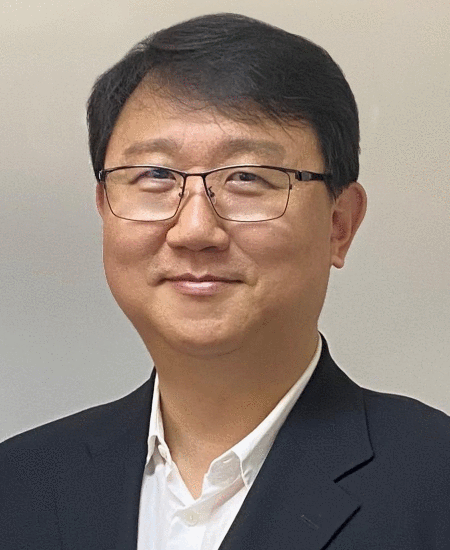}}]{Seung-Hyun Kong}(M'06--SM'16) is an Associate Professor in the CCS Graduate School of Mobility, Korea Advanced Institute of Science and Technology (KAIST), where he has been a faculty member since 2010. He received a B.S. degree in Electronics Engineering from Sogang University, Korea, in 1992, an M.S. degree in Electrical and Computer Engineering from Polytechnic University (merged to NYU), New York, in 1994, and a Ph.D. degree in Aeronautics and Astronautics from Stanford University, Palo Alto, in 2005. From 1997 to 2004 and from 2006 to 2010, he was with companies, including Samsung Electronics and Nexpilot, both in Korea, Polaris Wireless in San Jose, and Qualcomm (Corporate R\&D) in San Diego, for advanced R\&D in mobile communication systems, assisted GNSS, and navigation. His current research interests include deep learning for perception and localization using 4D radar, multimodal sensor fusion, and reinforcement and imitation learning algorithms for end-to-end autonomous driving. He has authored more than 100 papers in peer-reviewed journals and conference proceedings and 14 patents, and his research group won the President's Award in the 2018 International Student Autonomous Driving Competition from the Korean government. He served as a Co-Program Chair of IEEE ITSC 2019, New Zealand, and the General Chair of IEEE IV 2024, Korea.

\end{IEEEbiography}

\vfill

\end{document}